\documentclass[10pt,conference]{IEEEtran}
\IEEEoverridecommandlockouts

\usepackage{cite}

\usepackage{amsmath}
\usepackage{amssymb}
\usepackage{amsfonts}
\usepackage{mathtools}
\usepackage{amsthm}

\usepackage{graphicx}
\usepackage{subcaption}
\usepackage{booktabs}
\usepackage{threeparttable}
\usepackage{wrapfig}
\usepackage{xcolor}
\usepackage[inline]{enumitem}
\usepackage{comment}
\usepackage{xspace}
\usepackage[T1]{fontenc}

\usepackage{bp-listings}
\newcommand{\tb}[1]{\texttt{\textbf{#1}}}

\newcommand{\MethodName}{\tb{BPRL}\xspace}

\usepackage{tikz}
\usetikzlibrary{arrows,automata,positioning,shapes,patterns.meta}
\tikzset{my lts style/.style={
    initial text=$ $,
    every state/.style={
        rectangle,
        align=left,
        text width=19mm,
        rounded corners,
    },
    node distance=4cm,
    ->,
    >=open triangle 45,
    auto,
    transform shape
    }
}

\theoremstyle{plain}

\theoremstyle{definition}

\theoremstyle{remark}

\usepackage{hyperref}
\usepackage[capitalize,noabbrev]{cleveref}
\usepackage{orcidlink}

\begin{document}

\title{BPRL: A Behavioral State Representation\\for Reinforcement Learning}

\author{\IEEEauthorblockN{Ron Tohar, Gilad Katz\,\orcidlink{0000-0001-9478-7550}, Achiya Elyasaf\,\orcidlink{0000-0002-4009-5353}}
\IEEEauthorblockA{\textit{The Stein Faculty of Computer and Information Science}\\
\textit{Ben-Gurion University of the Negev}\\
Beer-Sheva, Israel\\
rontoh@post.bgu.ac.il, giladkz@bgu.ac.il, achiya@bgu.ac.il}}

\maketitle

\begin{abstract}
Building a reinforcement-learning (RL) system typically begins with implementing the environment as an object-oriented program---a simulator, from which the programmer manually derives the agent's observation by deciding which variable values to expose. This raises two issues. First, the manual derivation is error-prone and must be redone for every new environment. Second, the result is a \emph{static snapshot} of what is currently true, not of where the system is in its behavioral progression: a door may be open, but the agent cannot tell whether it was closed before or required a key to unlock it.\\
We present \textbf{BPRL} (Behavioral-Programming Reinforcement Learning), a model-driven approach that addresses both issues. We specify the environment in Behavioral Programming (BP), a scenario-based modeling paradigm, as a set of behavioral threads (b-threads), each implementing one behavioral aspect, e.g., door locking or key possession. The same model is dual-used: executing the b-threads drives the environment dynamics, and reading off each b-thread's current synchronization point \emph{automatically} yields the agent's observation---no manual derivation, and a single source of truth that cannot drift out of sync. Moreover, this observation is \emph{dynamic} rather than static: each dimension records where a behavior is in its lifecycle (e.g., locked\,$\rightarrow$\,unlocked\,$\rightarrow$\,open), exposing temporal structure that a flat variable snapshot cannot. Environments are built by composing a small set of reusable behaviors, and the observation scales automatically with the model.\\
Across six MiniGrid environments of increasing difficulty and two RL algorithms (PPO and A2C), the auto-derived representation consistently matches or substantially outperforms the conventional hand-built grid input without any manual feature engineering, and often learns tasks that the grid baseline fails to solve.
\end{abstract}

\section{Introduction}
Reinforcement learning (RL) is a standard way to build systems that make sequential decisions, from robotics and games to autonomous control. Yet engineering such a system is not a single programming task but two. The developer must build the \emph{environment}---the executable simulator that encodes the domain's objects, rules, and dynamics---and, separately, the agent's \emph{observation encoder}---the feature representation that translates raw environment state into the vector or tensor the learner consumes. These two artifacts encode heavily overlapping domain knowledge: the same notion of, e.g., ``a door that can be locked, unlocked, and opened'' appears once in the simulator's transition logic and again, restated, in whatever features expose that door's status to the agent.

In practice, these artifacts are often implemented separately and evolve independently. When the environment changes, the encoder must be updated manually, which can introduce inconsistencies and lead to repeated feature engineering efforts. This maintenance and consistency burden is exactly the kind of problem that model-driven engineering addresses by deriving multiple artifacts from a single model rather than hand-writing each one~\cite {schmidt2006mde, france2007mde}. Beyond this maintenance issue, there is also a representation issue: even a correctly hand-designed encoder is typically a static snapshot of variable values, capturing what is true now but not where the system is in the progression of each behavioral aspect.

We propose \MethodName{}, a model-driven approach in which a \emph{single} behavioral specification is used both to execute the environment dynamics and to derive the agent's observations. We use Behavioral Programming (BP)~\cite{harel2012behavioral}, an aspect-oriented modeling paradigm with formal, executable semantics, to specify the environment as a set of behavioral threads (b-threads), each capturing one behavioral aspect. The representation is obtained automatically from the b-threads' states. This creates a single source of truth for dynamics and observation, avoiding a separate manual encoding step and, more importantly for learning, yielding a structured observation in which each dimension corresponds to where a behavior is in its lifecycle rather than only to current variable values.

The resulting observation emphasizes temporal-behavioral structure. For example, a door-related dimension can encode progression such as locked\,$\rightarrow$\,unlocked\,$\rightarrow$\,open, rather than only whether a door is currently open. This is the core modeling intuition behind our approach, and we discuss its relation to other modeling paradigms in \cref{related-work:declarative-languages}.

Because BP composes behaviors incrementally, the specification is assembled from a small, reusable set of behaviors combined non-intrusively---an agent, a map, a door, a key. New environments are built by composing existing behaviors with new ones, rather than by rewriting; and, crucially, the observation scales automatically with the model, so adding a behavior never requires using a separate encoder. We illustrate the approach with MiniGrid~\cite{MinigridMiniworld23}, a widely used grid-world suite, by building six environments of increasing difficulty from a single shared set of behaviors.

% We are careful about what the derived representation does and does not provide. 
The derived observation is \emph{not smaller} than the raw symbolic grid, but it is \emph{structured}: it exposes each behavior's latent, temporally evolving state---such as an object's pickup status or the current task phase---as separable, semantically typed dimensions, rather than leaving the agent to infer this structure from a flat grid tensor. In this paper, we evaluate this idea through learning outcomes: does the auto-derived representation train agents as effectively as, or better than, the conventional hand-built grid input?

\smallskip\noindent\textbf{Contributions.} This paper makes three contributions:
\begin{itemize}[left=4pt, itemsep=2pt, topsep=2pt, parsep=0pt]
\item \textbf{An automatic BP-derived state representation from a single source of truth.} One model-driven behavioral specification is used to execute the environment and derive observations, eliminating a separate manual encoding step.
\item \textbf{A compositional BP implementation pattern} for MiniGrid-style tasks, where new mechanics are added by composing behaviors non-intrusively.
\item \textbf{An empirical study} across six environments and two RL algorithms (PPO and A2C) showing that BP-derived observations learn as well as or better than the conventional hand-built grid input.
\end{itemize}
Beyond these, specifying the environment in BP may also provide software-engineering benefits, which we discuss as secondary implications and future work.

\section{Preliminaries}
\subsection{Behavioral Programming (BP)}
BP is a well-established paradigm for constructing reactive systems through the incremental composition of desired behaviors~\cite{harel2012behavioral,Elyasaf2020COBP}, with robust mathematical semantics and implementations in languages such as JavaScript and Python. This foundation has supported extensive research in fields such as model checking~\cite{Harel2011ModelcheckingBehavioral}, compositional verification~\cite{Harel2013ComposingProvingCorrectness}, and synthesis~\cite{Kugler2011SynthesizingBiological}. Recent work has also explored the integration of BP with DRL (see \cref{realted-work:bp-based-approaches}). In BP, developers implement \textit{behavioral threads} (b-threads), each specifying what the system may, must, or must not do. For example, a b-thread might enforce that ``at each timestep, the agent may move forward or rotate $90^\circ$ left/right.'' The collection of such b-threads forms a \textit{behavioral program} (b-program).

% Each b-thread can be viewed as a labeled transition system, where each state corresponds to a \textit{synchronization point}, in which the b-thread specifies its stance toward upcoming system events by declaring:
Each b-thread can be viewed as a labeled transition system (LTS), with each state being a \textit{synchronization point}, at which the b-thread specifies its stance toward upcoming system events by declaring:

\begin{itemize}[itemsep=2pt, parsep=1pt, topsep=1pt]
    \item \textit{Requested events:} events the b-thread actively proposes,
    \item \textit{Blocked events:} events it seeks to prevent,
    \item \textit{Waited-for events:} events it observes but does not influence.
\end{itemize}
Once all b-threads reach a synchronization point and place their declarations, they suspend. An event arbitrator selects a single requested, unblocked event and resumes all b-threads that requested or waited for it. Upon resuming, they move to their next synchronization point. To illustrate these concepts, we implement several MiniGrid environments using BP. 

The full semantics of BP are provided in \cite{Harel2010ProgrammingJava}. We do not reproduce them here, as they are defined for general-purpose programming rather than specifically for DRL. We do focus on the components relevant to our RL framework.
% \hspace{0px}
\begin{figure}[t]
% \begin{center}
\centering
    %  -- - Figure 1  -- -
    \begin{subfigure}[t]{0.25\linewidth}
        \includegraphics[width=\linewidth]{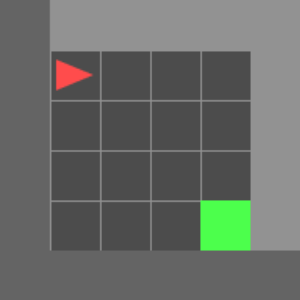}
        \caption{Empty}
    \end{subfigure}
    \hfill
    \begin{subfigure}[t]{0.25\linewidth}
        \includegraphics[width=\linewidth]{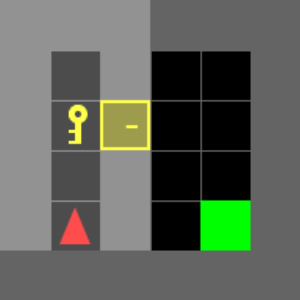}
        \caption{DoorKey}
    \end{subfigure}
    \hfill
    \begin{subfigure}[t]{0.46\linewidth}
        \includegraphics[width=\linewidth]{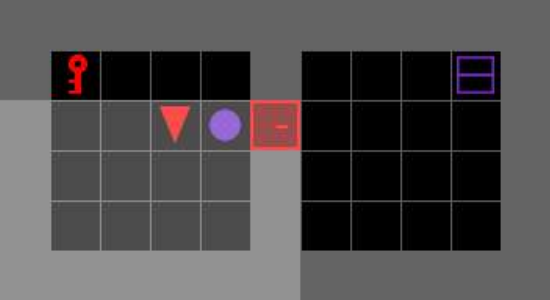}
        \caption{Blocked-Unlock-Pickup}
    \end{subfigure}
    \caption{MiniGrid environments. \texttt{Empty} requires the agent to reach a goal. \texttt{DoorKey} requires finding a key and opening a door to reach the goal. \texttt{Blocked-Unlock-Pickup} requires the agent to move a blocking object, pick up a key, open a door, and pick up a box.}
    \label{fig:minigrid_envs}
% \end{center}
\end{figure}

\subsection{MiniGrid}
\textit{MiniGrid} is a suite of lightweight, configurable, grid-world environments widely used in RL research~\cite{MinigridMiniworld23}. Each environment presents goal-driven tasks in a discrete space where an agent interacts with objects such as doors, keys, and boxes. The layout is randomized each episode, encouraging generalization rather than memorization. Agents operate under a limited action space, which includes moving forward, rotating, picking up and dropping objects, and opening or closing doors. Representative environments are depicted in \cref{fig:minigrid_envs}.

\noindent A major challenge in MiniGrid is its sparse reward structure: a non-zero reward is given only upon task completion,
\[
R =
\begin{cases}
1 - 0.9\,\dfrac{t}{T}, & \text{if the task is solved at step } t,\\[3pt]
0, & \text{otherwise,}
\end{cases}
\]
where $t$ is the number of steps taken and $T$ is the maximum episode length. This leads to difficult long-horizon credit assignment, exploration challenges, and an absence of intermediate feedback signals---all recognized as challenging problems in RL~\cite{raileanu2020ride, campero2021amigo}.

\section{The Proposed Method: \MethodName}
\label{sec:bprl}
This section is organized as follows. We first describe how to implement environments using our BP-based approach. We then elaborate on the BPRL framework and its novel automated state encoding process. Finally, we describe how BPRL can be applied to improve learning in existing non-BP environments.

\subsection{Implementing MiniGrid with BP}
\label{sec:bprl:minigrid}
As is standard in DRL, manual implementation of the environment is a prerequisite. Our method is no different in this regard; we simply propose that this implementation be done using Behavioral Programming (BP) instead of a general-purpose language like Python. Although this approach requires some familiarity with the BP paradigm, we note that recent advancements can lower this barrier, as Large Language Models (LLMs) have proven effective in translating natural language requirements into BP code~\cite{yaacov2024boosting, harel2024enhancing}.

% A key advantage of our approach is \textit{the automation of a subsequent, typically manual, step}. In a standard DRL framework, after defining the environment's logic, the programmer must then manually design and implement the state representation that is fed to the DRL agent (e.g., a vector or a matrix). \textit{Our framework eliminates this manual encoding step entirely} by automatically translating the state of the implemented BP model into a consistent state representation. This automation relieves the user of this engineering effort.

% A key advantage of our approach is \textit{the automation of a subsequent, typically manual, step}. In a standard DRL framework, after defining the environment's logic, the programmer must manually design and implement the state representation fed to the agent (e.g., a vector or matrix). \textit{Our framework eliminates this manual feature engineering step} by automatically translating the state of the BP model into a consistent state representation. While this does not necessarily remove the need for all forms of state construction, it greatly simplifies the process and, in many cases, may serve as a direct replacement with strong results. This automation relieves the user of much of the engineering effort otherwise required.

To demonstrate the implementation process, we use the MiniGrid-Empty and MiniGrid-DoorKey environments. These examples show how BP's features facilitate modular and incremental development while also serving to clarify the paradigm's core concepts.

Our implementation is written in BPpy, a Python-based framework for Behavioral Programming~\cite{bppy}. In this framework, b-threads are implemented as generator functions, and synchronization points are represented by \texttt{yield sync(...)} calls, which halt the b-thread until the next event selection. Each sync statement encapsulates the blocked, requested, and waited-for events. The full implementations can be found at \url{https://github.com/ronTohar1/Minigrid_BP_implementation}.

\paragraph{MiniGrid-Empty} \cref{fig:listing1} shows the b-program for the \textit{MiniGrid-Empty} environment. Each b-thread in the program specifies and enforces a particular aspect of the environment's logic -- such as blocking agent movement into walls (\texttt{wall}), placing the agent at the initial location to start the simulation (\texttt{start}), or waiting for the agent to reach the goal before ending the episode (\texttt{goal}). Rotation b-threads manage orientation, as detailed in our repository. Notably, the \texttt{Move\_forward\_only} b-thread constrains the agent to move only forward relative to its current orientation, blocking all other movement events by continuously monitoring the agent's state and updating valid actions accordingly.

\paragraph{MiniGrid-DoorKey} The MiniGrid-Empty environment features simple behaviors, with greater complexity arising in each subsequent environment. We extend the MiniGrid-Empty implementation (\cref{fig:listing1}) to model the more complex \textit{MiniGrid-DoorKey} environment by adding new b-threads (\cref{fig:listing2}) \textbf{without modifying or refactoring the existing code}. This demonstrates \textit{non-intrusive extensibility}: the ability to scale system complexity by adding independent behavioral modules without altering previous functionality. We will show in the following section that, just as the code scales non-intrusively, the BPRL framework automatically scales the state vector $\sigma_{BP}$ to include these new behaviors without manual re-engineering. For example, the door's two states (close or open) are handled not by a boolean variable, but through the \texttt{door\_alternate\_open\_close} b-thread, which behaviorally alternates between waiting for the door to open (while blocking closing) and waiting for it to close (while blocking opening), starting from the closed state.

Similarly, the \texttt{door\_unlock\_with\_key} b-thread tracks the agent's interactions with the key: it enables unlocking the door only when the agent possesses the key and reverts to the locked state if the key is dropped before unlocking; once unlocked, the agent may freely open and close the door, regardless of the key. For brevity, some auxiliary behaviors related to the door and key are omitted.
% The alternating behavior is depicted in Figure~\ref{fig:b-threads_as_transition_system}.

\begin{figure*}[ht]
\centering
\begin{minipage}{0.48\textwidth}
% \vspace{0pt}
\begin{lstlisting}[
   breaklines=true, 
  breakatwhitespace=true, 
  basicstyle=\fontsize{8}{10}\selectfont,
  numbers=none,
  frame=single,
  captionpos=b,
  caption={A BPpy implementation of the MiniGrid Empty environment. Each b-thread is responsible for a different behavioral aspect, requesting, blocking, and waiting for events at synchronization points. A domain-agnostic execution engine runs these b-threads, creating a cohesive behavior consistent with all of them.},
  label={fig:listing1},
   ]
@b_thread
def wall(x, y):
   yield sync(block=Move(x, y))

@b_thread
def start(agent_x, agent_y):
   # Place agent at initial location
   yield sync(request=Move(agent_x, agent_y)) 

@b_thread
def goal(x,y):
   yield sync(waitFor=Move(x,y))
   yield sync(block=All(), terminated=True)
    
# .... Rotation b-threads that manage the orientation of the agent.

@b_thread
def move_forward_only(initial_orientation):
   orientation = initial_orientation
   event = yield sync(waitFor=any_move_event) # initial move event
   x,y = event.data["x"], event.data["y"]
    
   while True:
       x_f,y_f = get_forward_location(x, y, orientation)
       # All Moves except for forward
       non_forward_moves = Any("Move").not(Move(x_f,y_f)) 
       event = yield sync(block=non_forward_moves, 
                waitFor=[any_move_event, any_rotate_event])
       # .... Update location and orientation based on event 
\end{lstlisting}
\end{minipage}
\hfill
\begin{minipage}{0.47\textwidth}
% \vspace{0pt}
\begin{lstlisting}[
   breaklines=true,
   breakatwhitespace=true,
   % postbreak=\mbox{\textcolor{red}{$\hookrightarrow$}\space},
   % basicstyle=\ttfamily\footnotesize,
   numbers=none,
   frame=single,
   basicstyle=\fontsize{8}{10}\selectfont,
   captionpos=b,
   caption={MiniGrid DoorKey environment: This BPpy implementation extends the \textit{MiniGrid-Empty} environment with door-specific behavior. The \texttt{door} b-thread blocks movement into the door's cell until it's opened. The \texttt{door\_alternate\_open\_close} b-thread enables toggling the door state, and the \texttt{door\_unlock\_with\_key} b-thread allows the agent to unlock the door only if it holds a key; it terminates after unlocking, allowing unrestricted door access thereafter. Key-related b-threads are omitted for brevity.},
   label={fig:listing2},
   ]
# All b-threads of the empty environment ($Listing~\ref{fig:listing1}$) plus the following b-threads:

@b_thread
def door(x,y):
   while True:
       yield sync(block=Move(x,y), waitFor=Open(x,y)) 
       yield sync(waitFor=Close(x,y))

@b_thread
def door_alternate_open_close(x,y):
   while True:
       yield sync(block=Close(x,y), waitFor=Open(x,y))
       yield sync(block=Open(x,y), waitFor=Close(x,y))

@b_thread
def door_unlock_with_key(x,y):
   while True:
       yield sync(block=Open(x,y), 
                  waitFor=any_pickup_event)  
       e = yield sync(waitFor=[any_drop_event, Open(x,y)])
       if e == Open(x,y):
           return # Door has been unlocked; no further intervention is needed
# ...
\end{lstlisting}
\end{minipage}
\end{figure*}

\subsection{Automatic State Representation}
\label{subsec:BPRL-Framework}
A key contribution of our framework is its ability to automatically derive a structured state representation directly from the BP environment model, eliminating the need for manual feature engineering. Crucially, the \emph{same} behavioral model that enforces the environment dynamics is the one whose internal state is read out as the agent's observation, so the two artifacts are a single source of truth and cannot drift apart. This process is rooted in the formal semantics of BP.

As we recall, each b-thread is formally a labeled transition system (LTS), in which each state corresponds to a synchronization point and each transition represents an event. For instance, the \texttt{door\_alternate\_open\_close} b-thread can be viewed as a simple LTS with two states representing the door being open or closed, and the Open and Close events trigger transitions between them. Our framework leverages this inherent structure to construct a state vector for the DRL agent.

% The encoding process is as follows (illustrated in \cref{fig:BPRL}). At any time step $t$, the state of a single b-thread is captured as a one-hot vector, $h^t \in \{0,1\}^{|S|}$, which indicates its current synchronization point out of its $|S|$ possible points. To form a complete representation of the behavioral program, we concatenate the vectors from all $n$ b-threads:
% $o^t_{\text{BP}} = \bigoplus_{i=1}^n h^t_i$.

\begin{figure}[ht]
    \vspace{-2em}
    \centering
    % \begin{center}
    % \includegraphics[width=\linewidth,trim={14cm 0 0 1.1cm},clip]{figures/BPRL_diagram_new.pdf}
    \includegraphics[width=\linewidth]{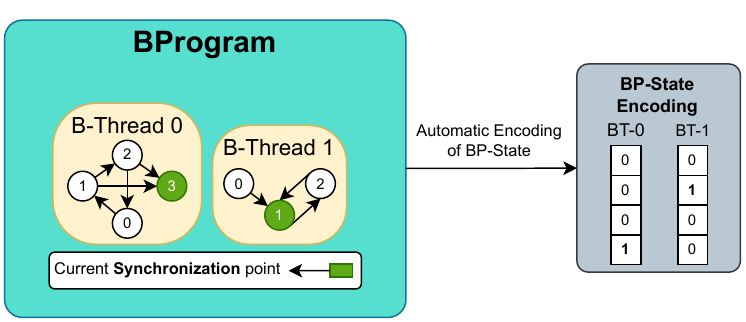}
    \caption{
    The automated state encoding process. The environment is modeled as a b-program composed of b-threads, where each b-thread is an LTS. The b-program's state is automatically encoded by combining one-hot vectors representing the current state of each b-thread.}
    \label{fig:BPRL}
    % \end{center}
\end{figure}

The encoding process is illustrated in \cref{fig:BPRL}. Let $S_i$ denote the set of synchronization points for the $i$-th b-thread. At each time step $t$, the state of b-thread $i$ is encoded as a one-hot vector $h^t_i \in \{0,1\}^{|S_i|}$,  which indicates its current synchronization point out of its $|S_i|$ possible points. We form the complete representation by concatenating these vectors across all $n$ b-threads:
$o^t_{\text{BP}} = \bigoplus_{i=1}^n h^t_i$.

The dimensionality of this concatenated vector is $\sum_i |S_i|$.
For practical implementation, we pad each one-hot vector to a uniform maximum length $K$, yielding a fixed-size representation of $n \times K$. In our MiniGrid implementation $K=5$: a b-thread's synchronization-point label ranges over five values, and b-threads that carry no informative state---such as wall and start markers---are excluded from the encoding. This simplification preserves modularity and interpretability without significant overhead, as most b-threads are concise, comprising only a few states. We refer to this final vector, $o^t_{\text{BP}}$, as \textit{BP-observation}.

It is important to be precise about size. Because location-indexed behaviors are instantiated per cell and per object (e.g., one cell b-thread per interior position), the number of contributing b-threads $n$---and therefore the dimensionality of $o^t_{\text{BP}}$ in the MiniGrid case---grows as $\Theta(\text{rows}\times\text{cols})$, the same order as the raw symbolic grid of size $H\times W\times 3$. \emph{The derived observation is thus not smaller than the grid.} Its value lies elsewhere, in how the same information is organized.

This resulting BP-observation is not merely a structural artifact; it is a \emph{structured} representation in which the benefit is semantic typing rather than compression. Because a synchronization point defines a b-thread's current status in its event-driven sequence, each component of the vector is a separable, semantically typed dimension that exposes directly a latent state of a behavioral aspect rather than leaving the agent to infer it from a flat grid. Concretely, \textit{the vector captures two critical dimensions of the system's state}:
\textbf{(i) Temporal Structure:} The progression and ordering of events for a specific behavioral aspect.
\textbf{(ii) Behavioral Intent:} The functional goal or role encoded within each active b-thread.

% A central advantage of our approach is that a symbolic, semantically rich representation of behavior is generated without additional programming effort. In standard DRL workflows, one must not only implement the environment's logic but also, as a separate manual step, construct a symbolic abstraction or feature layer if a higher-level representation is desired. The BPRL framework eliminates this second step entirely: \textit{the very same BP model that specifies the environment's dynamics automatically yields the state representation}.

% It is important to distinguish between \textit{environment modeling} and \textit{feature engineering}. All RL tasks require the former (implementing the transition dynamics). In standard workflows, after modeling the environment, a researcher must often perform a second manual step: designing a feature vector that helps the agent learn. BPRL strictly automates this second step. By modeling the environment in BP, the semantically rich state representation is derived for free, eliminating the need for manual feature selection.

% Furthermore, BPRL preserves modularity: new b-threads can be added without refactoring (Listings~\ref{fig:listing1},~\ref{fig:listing2}), automatically expanding the state representation. This combination of automatic representation, low overhead, and scalable design makes BPRL a practical and powerful tool.

It is important to distinguish between \textit{environment modeling} and \textit{feature engineering}. All RL tasks require the former. In standard workflows, after modeling the environment, a researcher often must perform a \textit{second manual step: designing a feature vector}. BPRL strictly automates this second step. By modeling the environment in BP, the structured, semantically typed representation is derived automatically, eliminating manual feature selection.

Furthermore, BPRL preserves modularity: new b-threads can be added without refactoring (Listings~\ref{fig:listing1},~\ref{fig:listing2}), and the observation expands automatically to include them---there is no separate encoder to update. This combination of a single source of truth, low overhead, and composable design is the core engineering advantage of BPRL.

\subsection{Boosting Existing Implementations with BP-Strategies}
\label{subsec:bp-strategies}
Beyond implementing an entire environment in BP, our framework also offers a lightweight method for enhancing existing non-BP implementations (e.g., those written in Python). This is achieved by augmenting the environment's native observations with small, targeted b-threads that inject high-level, symbolic knowledge. We refer to these manually-defined b-threads as \textbf{\textit{BP-strategies}}.

It is crucial to distinguish this approach from our core proposal. In the core proposal, \textit{a complete, structured state representation is derived in full and automatically} from the environment's BP specification, exposing structure that the environment model \emph{already} contains. BP-strategies serve a complementary and non-overlapping purpose: they are the principled channel for knowledge that lives \emph{outside} the environment model. A domain expert frequently holds heuristic priors that are not part of the environment's dynamics---for instance, that spinning in place is wasteful, or that immediately undoing a move is unproductive. Such priors are navigation knowledge, not environment rules, and therefore can never be auto-derived from the model, however complete the derivation. BP-strategies make this extra-model knowledge injectable in a controlled way. This positions the two mechanisms as complementary by construction rather than competing.

The choice of BP---rather than standard Object-Oriented Programming (OOP) feature engineering---to author these strategies rests on the same engineering property that motivates our core contribution: non-intrusiveness. Adding a temporal feature in OOP typically means threading mutable auxiliary state through the simulator: new fields, updated inside the environment's \texttt{step()} logic, coupling the feature to the environment it observes. A BP-strategy, by contrast, is an independent b-thread over the event stream; the base environment is never touched. Moreover, a procedural feature such as a consecutive-turn counter is not maintained as explicit bookkeeping state at all: it is implicit in the b-thread's position within its own control flow (i.e., its current synchronization point), which is the very same mechanism underlying our automatic BP-observation encoding (Section~\ref{subsec:BPRL-Framework}). Traditional OOP naturally encourages modeling an environment as a static collection of variables; BP is designed to model independent, concurrent aspects of behavior over time. When an engineered feature represents an ongoing process or a temporal pattern rather than an instantaneous state, BP is therefore the more natural fit, expressing the heuristic as \emph{where the agent is in a scenario} rather than as scattered counters.

We explore this ``manual boosting'' approach for three reasons:
\begin{enumerate}[topsep=0pt, itemsep=0ex, partopsep=0ex, parsep=0ex]
\item \textbf{Complementary knowledge injection.} To demonstrate that BP-strategies provide a controlled channel for injecting domain-knowledge, establishing the two mechanisms as complementary rather than redundant.
\item \textbf{A paradigm-controlled baseline.} To establish a baseline for comparing hand-crafted features against our automated representation, while holding the modeling paradigm fixed. Authoring the manual baseline in BP is a deliberate confound-control choice: had we built it with OOP features, any observed gap could be attributed to OOP-vs-BP rather than to manual-vs-automated design. By expressing both arms in BP, the only free variable is manual feature design versus automated derivation.
\item \textbf{A low-commitment adoption path.} To show that practitioners can obtain BP's benefits without rewriting an existing environment. Most RL practitioners rely on benchmark suites they did not author and will not reimplement; BP-strategies let them \emph{wrap rather than rewrite}, adding or removing individual features a la carte. The five configurations we evaluate can thus be read as points on a single manual-to-automated design spectrum, with strategies as its brownfield entry point.
\end{enumerate}

Our selection of specific strategies was guided by the principle of comparable human effort. The main advantage of using BP for state representation (BP-observation) is the natural alignment of the code to the requirements; the b-threads are essentially a formal representation of the requirement text. To create a fair comparison, we sought a baseline that reflects a similar workflow: just as the BP-observation user translates \textit{requirements} into BP, the BP-strategy user translates \textit{simple heuristics} into BP. We selected strategies representing a comparable level of human effort to writing the environment specs, avoiding overly complex algorithmic features to ensure a fair comparison of ``natural'' manual design vs. automated derivation. 
%\gilad{To harden the effort-comparability claim against the Threats-to-Validity caveat, consider grounding ``comparable effort'' in a concrete proxy---e.g., b-thread state counts or LOC per strategy vs. per environment b-thread---so it reads as a measured quantity rather than an author judgment.}

To demonstrate this flexibility, we implemented four BP-strategies. Two are simple, task-agnostic heuristics reflecting expert knowledge about efficient navigation: (i) counting consecutive clockwise turns and (ii) counting consecutive counterclockwise turns. These features help the agent recognize redundant patterns such as repeatedly turning in the same direction or immediately undoing a movement. The other two are more complex, task-specific features: (iii) tracking the agent's distance to its current objective (key or door), and (iv) encoding the current high-level task phase (e.g., a ``search for key'' phase followed by a ``search for door'' phase). Together, these provide explicit, high-level context about progress toward the goal. We note that the two navigation heuristics are written purely against the event vocabulary and are thus environment-agnostic and directly portable, whereas the distance and phase features are task-specific; we therefore claim broad reusability for the former and non-intrusive modularity for all four.

% Because a BP-strategy is a small, self-contained translation of a natural-language heuristic into a b-thread, this authoring step is itself a natural target for LLM-assisted synthesis, as recent work on generating BP code from requirements suggests \gilad{cite the two existing LLM-to-BP refs here---the REW'24 and MODELSWARD'24 entries currently indexed [12],[13].}; the manual effort is thus not merely comparable to but partly automatable. Finally, because strategies are b-threads with formal, executable semantics, they inherit BP's amenability to model checking and can be tested and verified in isolation from the environment they augment \cite{Behavioral programming model checking and verification, 2024}.

All strategies and their observation vectors were manually designed and concatenated with the original MiniGrid observation along the spatial dimension, yielding an extended representation that integrates raw sensory input with high-level procedural cues.

\begin{table*}[htb]
\footnotesize
\centering
\begin{threeparttable}
\resizebox{\textwidth}{!}{%
\begin{tabular}{lcccccc}
\toprule
 \multicolumn{1}{l}{\textbf{PPO agent}} & Empty 6x6 & Unlock & DoorKey 6x6 & DoorKey 8x8 & Unlock-Pickup & Blocked-Unlock-Pickup \\
\midrule
Original & 0.97 ± 0.007 & 0.971 ± 0.015 & 0.938 ± 0.063 & 0.958 ± 0.01 & 0.849 ± 0.249 & 0.001 ± 0.001 \\
Frame-Stack & 0.981 ± 0.014 & 0.973 ± 0.002 & \textbf{0.968 ± 0.002} & 0.942 ± 0.071 & 0.06 ± 0.085 & 0.0 ± 0.001 \\
RPPO with Original & 0.948 ± 0.006 & 0.843 ± 0.148 & 0.932 ± 0.172 & 0.733 ± 0.322 & 0.067 ± 0.149 & 0.0 ± 0.001 \\
\cmidrule(lr){2-7}

Original + Strategies & 0.969 ± 0.005 & 0.963 ± 0.025 & 0.943 ± 0.061 & 0.951 ± 0.015 & 0.951 ± 0.015 & 0.017 ± 0.083 \\
BP-obs & 0.983 ± 0.022 & 0.974 ± 0.001$^{\ddagger}$ & 0.963 ± 0.005 & 0.887 ± 0.185 & 0.955 ± 0.003 & 0.396 ± 0.456$^{\dagger\ddagger}$ \\
BP-obs + Original & \textbf{0.987 ± 0.006} & \textbf{0.975 ± 0.015} & 0.964 ± 0.018 & \textbf{0.965 ± 0.005}$^{\ddagger*}$ & 0.951 ± 0.055$^{\dagger\ddagger}$ & 0.408 ± 0.459$^{\dagger\ddagger}$ \\
BP-obs + Original + Strategies & 0.984 ± 0.011$^{\ddagger*}$ & 0.944 ± 0.141 & 0.966 ± 0.012$^{\ddagger}$ & 0.957 ± 0.013$^{\ddagger}$ & \textbf{0.959 ± 0.011}$^{\dagger\ddagger}$ & \textbf{0.485 ± 0.454}$^{\dagger\ddagger}$ \\
\midrule
\end{tabular}
}

\vspace{-0.8mm}

\resizebox{\textwidth}{!}{%
\begin{tabular}{lcccccc}
\midrule
 \multicolumn{1}{l}{\textbf{A2C agent}} & Empty 6x6 & Unlock & DoorKey 6x6 & DoorKey 8x8 & Unlock-Pickup & Blocked-Unlock-Pickup \\
\midrule
Original & 0.989 ± 0.002$^{\ddagger}$ & 0.055 ± 0.021 & 0.074 ± 0.038 & 0.012 ± 0.01 & 0.003 ± 0.002 & -- \\
Frame-Stack & 0.81 ± 0.017 & 0.052 ± 0.015 & 0.05 ± 0.009 & 0.033 ± 0.035 & 0.003 ± 0.002 & -- \\
\cmidrule(lr){2-7}
Original + Strategies & 0.862 ± 0.011 & 0.051 ± 0.009 & 0.109 ± 0.056 & 0.127 ± 0.183$^{\dagger}$ & 0.005 ± 0.004 & -- \\
BP-obs & 0.991 ± 0.002$^{\dagger\ddagger}$ & 0.946 ± 0.097$^{\dagger\ddagger}$ & 0.877 ± 0.257$^{\dagger\ddagger}$ & 0.907 ± 0.017$^{\dagger\ddagger}$ & 0.848 ± 0.215$^{\dagger\ddagger}$ & -- \\
BP-obs + Original & \textbf{0.992 ± 0.0}$^{\dagger\ddagger}$ & \textbf{0.974 ± 0.006}$^{\dagger\ddagger}$ & 0.856 ± 0.229$^{\dagger\ddagger}$ & \textbf{0.954 ± 0.02}$^{\dagger\ddagger}$ & \textbf{0.938 ± 0.025}$^{\dagger\ddagger}$ & -- \\
BP-obs + Original + Strategies & \textbf{0.992 ± 0.0}$^{\dagger\ddagger}$ & \textbf{0.974 ± 0.006}$^{\dagger\ddagger}$ & \textbf{0.975 ± 0.005}$^{\dagger\ddagger}$ & 0.935 ± 0.025$^{\dagger\ddagger}$ & 0.937 ± 0.032$^{\dagger\ddagger}$ & -- \\
\bottomrule
\end{tabular}
}
\begin{tablenotes}
\footnotesize
\item``Significantly better'' denotes statistical significance according to unpaired two-sample t-tests ($p < 0.05$). 
\item[$^{*}$] Significantly better than \textit{Original} observation. 
\item[$^{\dagger}$] Significantly better than all non-BP baselines (\textit{Original, Frame-Stack, RPPO}). 
\item[$^{\ddagger}$] Significantly better than \textit{Original + Strategies}.
\item \textit{--}: no A2C configuration solved \texttt{Blocked-Unlock-Pickup}. 

\end{tablenotes}
\end{threeparttable}

\caption{PPO and A2C performance: Mean ± Std final reward across environments for each configuration. Best-performing configurations per environment are boldfaced.}
\label{tab:ppo_a2c_perf_mean_std}
\end{table*}

\section{Experiments}
We now ask whether the unified, auto-derived representation trains agents as effectively as the conventional, separately engineered grid input. We evaluate \MethodName by integrating it into two popular DRL algorithms: Proximal Policy Optimization (PPO)~\cite{DBLP:journals/corr/SchulmanWDRK17} and Advantage Actor-Critic (A2C)~\cite{mnih2016asynchronousmethodsdeepreinforcement}. We evaluated the algorithms' performance in multiple MiniGrid environments. All experiments were carried out using the Stable-Baselines3 (SB3) library \cite{stable-baselines3}.

\subsection{Baselines and Observation Variants}
To evaluate the effectiveness of our BP-based state representation, we compare several configurations across PPO and A2C agents:

\noindent \textbf{Standard Baselines:}
\begin{itemize}[left=15pt, itemsep=3pt, topsep=2pt, parsep=0pt]
    % \item \textit{Original:} The default MiniGrid symbolic observation (non-RGB). This is a $H \times W \times 3$ integer grid encoding object type, color, and state, rather than a visual pixel array.
    \item \textit{Original:} We use a fully observable $H \times W \times 3$ grid encoding the entire environment (object type, color, state), rather than the standard partially observable view. This ensures both agents possess identical global information; the difference lies solely in the representation structure (symbolic BP state vs. grid tensor), preventing any information asymmetry.
    
    \item \textit{Frame-Stack:} A stack of the last 4 original observations to provide temporal context.
    \item \textit{Recurrent PPO:} A PPO variant using an LSTM to model temporal dependencies (PPO only).
\end{itemize}

\noindent Crucially, all configurations operate on the same fully observable global state defined above: the BP-observation is a deterministic re-encoding of that state into per-behavior synchronization points rather than additional information. Every BP dimension is recoverable from the fully observable grid---for example, a key absent from all cells must be held by the agent---so the BP-observation introduces no privileged or hidden state and is Markovian, carrying the same information as the \textit{Original} grid. Frame-Stack and Recurrent PPO are standard strong baselines that additionally grant the grid temporal modeling capacity---a four-frame history and an LSTM, respectively. Because these added-capacity baselines still do not close the gap, BP's advantage is attributable to how the shared information is \emph{structured}, not to extra information or added memory.

\noindent \textbf{BP-based Variants:}
\begin{itemize}[left=15pt, itemsep=4pt, topsep=2pt, parsep=0pt]
    \item \textit{Original + Strategies:} Original observation augmented with manually engineered BP-strategies.
    \item \textit{BP-obs:} Our \emph{automatically generated} representation derived solely from b-thread states (no grid input).
    \item \textit{BP-obs + Original:} Concatenation of the BP-obs and Original observations.
    \item \textit{BP-obs + Original + Strategies:} Concatenation of all three sources: Original, automated BP-obs, and manual BP-strategies.
\end{itemize}
\subsection{Experimental Setup \& Metrics}
For the DRL agents, we used a fixed neural network architecture: a CNN for feature extraction followed by a fully connected network (FCN) for policy and value prediction. We evaluated our approach with six MiniGrid environments of varying complexity: \texttt{Empty 6x6}, \texttt{DoorKey 6x6}, \texttt{DoorKey 8x8}, \texttt{Unlock}, \texttt{Unlock-Pickup}, and \texttt{Blocked-Unlock-Pickup}. Hyperparameters were optimized across all six MiniGrid environments.
% Additional details on these environments are provided in the supplementary material.

% For the DRL agents, we used a fixed architecture: a CNN for feature extraction followed by a fully connected network (FCN). Hyperparameters were optimized across all six MiniGrid environments: \texttt{Empty 6x6}, \texttt{DoorKey 6x6}, \texttt{DoorKey 8x8}, \texttt{Unlock}, \texttt{Unlock-Pickup}, and \texttt{Blocked-Unlock-Pickup} (details in \cref{sec:appendix:minigrid}).

BP-observations were first processed through a dedicated two-layer FCN. When used alone, the resulting feature vector was passed directly to the main FCN for policy and value prediction. When combined with standard MiniGrid observations, these were first encoded by a CNN, and the resulting feature vector was concatenated with the BP-observation FCN output before being passed to the main FCN. The neural architecture and hyperparameters were optimized on the original MiniGrid observations, and the same configuration was then applied in our BPRL experiments to ensure comparability. Full architectural details are provided in the supplementary material.

We evaluated performance by comparing \textit{sample efficiency}, \textit{convergence rate}, and \textit{maximum reward} across the different configurations. For each configuration, metrics were computed as the mean and standard deviation of episode rewards, averaged over at least 30 runs with different random seeds.

\subsection{Results}
\label{sec:results}
Because every configuration is evaluated on the same fully observable, Markovian state, the differences reported below reflect how that information is represented, not any disparity in information access. Our results for the PPO and A2C algorithms are presented in \cref{tab:ppo_a2c_perf_mean_std}, with the corresponding training curves in \cref{fig:ppo_results,fig:a2c_results}. Across almost all environments and under both algorithms, BP-based state representations outperform the baseline configurations, with agents consistently achieving higher final rewards; in both cases, the manually crafted BP-strategies (\textit{Original + Strategies}) underperform relative to the automatically generated BP-derived observations. 
The contrast is sharpest for A2C. As a weaker on-policy learner, its non-BP baselines fail to learn nearly all of the harder tasks, yielding a final reward of just 0.055 on \texttt{Unlock} and 0.003 on \texttt{Unlock-Pickup}. However, equipping the same agent with the BP-derived observation boosts its score to roughly 0.85 or higher on these tasks. When combined with the grid input, performance reaches up to 0.97. Ultimately, this representation turns otherwise unsolved tasks into solved ones, rather than merely improving an already-working agent. Note that while we evaluated A2C on all six environments, no configuration solved \texttt{Blocked-Unlock-Pickup}, so it is omitted from the A2C results.

Unpaired two-sample t-tests confirm that BP-derived observations significantly outperform baselines in most environments under both algorithms ($p < 0.05$), and this statistical evidence is complemented by a substantial practical advantage: agents using BP-observations demonstrate markedly improved \textit{sample efficiency}, reaching high performance with far fewer interactions than the baselines. This efficiency gain, analyzed in more detail below, underscores the strength and high applicability of BPRL to a range of DRL problems.

Our experimental results support our central claim: deriving the agent's observation from the same BP model that specifies the environment yields a structured, task-relevant representation that enables more sample-efficient and stable learning in sequential decision-making tasks, without any separately engineered feature encoder. 

\subsection{Analyzing Convergence Speed}
Our BP-based observations enable faster learning and convergence in DRL algorithms. As shown in \cref{tab:a2c_ppo_perf-unlock-combined}, BP-based methods -- especially \textit{BP-obs + Original} and \textit{BP-obs + Original + Strategies} -- consistently achieve significantly higher rewards than non-BP baselines throughout training steps, for both PPO and A2C. For example, PPO's BP-observation variant reaches a mean reward of 0.409 after 150K steps, compared to 0.122 for the best non-BP baseline (a 235\% increase), while A2C shows nearly a 600\% improvement on the same task at 600K steps. 

These large margins highlight the improved \emph{sample efficiency} of BP-derived observations: agents require substantially fewer interactions with the environment to achieve strong performance.
\cref{fig:ppo_results,fig:a2c_results} visually reinforce this advantage for PPO and A2C respectively: because the two figures share the same observation configurations, the same pattern is visible across both algorithms---BP-based methods converge faster and more consistently across tasks, reaching high rewards in considerably fewer training steps. The effect is most pronounced for A2C, where the non-BP curves remain essentially flat on the harder environments while the BP-observation curves rise to convergence. Taken together, these results underscore the effectiveness of BP-derived observations in improving the efficiency of DRL training. Notably, the BP-based variants also surpass Frame-Stack and Recurrent PPO on the harder tasks---baselines that likewise inject temporal context---indicating that the gains stem from the \emph{structure} of the BP-observation rather than from any added temporal capacity.

\begin{table*}[htb]
      \resizebox{\textwidth}{!}{%
  \begin{tabular}{@{}p{2.4cm}|rrrrr|rrrrr@{}}
\toprule
  \multicolumn{1}{l}{\textbf{PPO agent}} & \multicolumn{5}{c|}{Unlock} & \multicolumn{5}{c}{Unlock Pickup} \\
\cmidrule(lr){2-6} \cmidrule(lr){7-11}
 & R@50k & R@150k & R@450k & R@700k & \% Solved & R@500k & R@1\,m & R@2.5\,m & R@3.75\,m & \% Solved \\
\midrule
Original & 0.055 ± 0.018 & 0.122 ± 0.050 & 0.579 ± 0.103 & 0.958 ± 0.015 & 100.000 & 0.003 ± 0.003 & 0.002 ± 0.003 & 0.216 ± 0.298 & 0.807 ± 0.280 & 86.538 \\
Frame-Stack & 0.048 ± 0.015 & 0.089 ± 0.042 & 0.761 ± 0.095 & 0.954 ± 0.009 & 100.000 & 0.002 ± 0.003 & 0.005 ± 0.004 & 0.023 ± 0.034 & 0.057 ± 0.080 & 0.000 \\
RPPO with Original & 0.045 ± 0.021 & 0.060 ± 0.028 & 0.182 ± 0.117 & 0.498 ± 0.226 & 74.194 & 0.003 ± 0.004 & 0.003 ± 0.005 & 0.006 ± 0.011 & 0.034 ± 0.108 & 0.000 \\
\cmidrule(lr){2-6} \cmidrule(lr){7-11}
Original + Strategies & 0.050 ± 0.021 & 0.231 ± 0.095 & 0.908 ± 0.028 & 0.964 ± 0.028 & 100.000 & 0.038 ± 0.057 & 0.267 ± 0.215 & 0.911 ± 0.133 & 0.948 ± 0.022 & 100.000 \\
BP-obs & 0.048 ± 0.020 & \textbf{0.409 ± 0.131} & 0.969 ± 0.003 & 0.974 ± 0.002 & 100.000 & 0.241 ± 0.173 & 0.785 ± 0.325 & \textbf{0.954 ± 0.008} & 0.956 ± 0.004 & 100.000 \\
BP-obs + Original & 0.050 ± 0.020 & 0.327 ± 0.105 & 0.951 ± 0.107 & 0.967 ± 0.074 & 100.000 & 0.216 ± 0.199 & 0.745 ± 0.366 & 0.914 ± 0.183 & 0.948 ± 0.093 & 98.000 \\
BP-obs + Original + Strategies & \textbf{0.056 ± 0.024} & 0.338 ± 0.124 & \textbf{0.970 ± 0.027} & \textbf{0.976 ± 0.010} & 100.000 & \textbf{0.310 ± 0.193} & \textbf{0.865 ± 0.229} & 0.937 ± 0.086 & \textbf{0.958 ± 0.015} & 100.000 \\
\midrule
\end{tabular}
  }

  \vspace{-0.8mm}

  \centering
  \resizebox{\textwidth}{!}{%
  \begin{tabular}{@{}p{2.4cm}|rrrrr|rrrrr@{}}
\midrule
  \multicolumn{1}{l}{\textbf{A2C agent}} & \multicolumn{5}{c|}{Unlock} & \multicolumn{5}{c}{Unlock Pickup} \\
\cmidrule(lr){2-6} \cmidrule(lr){7-11}
 & R@300k & R@600k & R@1.50\,m & R@2.25\,m & \% Solved & R@1\,m & R@2\,m & R@5\,m & R@7.50\,m & \% Solved \\
\midrule
Original & 0.052 ± 0.015 & 0.059 ± 0.019 & 0.053 ± 0.019 & 0.058 ± 0.016 & 13.333 & 0.002 ± 0.001 & 0.003 ± 0.001 & 0.005 ± 0.002 & 0.001 ± 0.001 & 0.000 \\
Frame-Stack & 0.059 ± 0.023 & 0.061 ± 0.021 & 0.045 ± 0.020 & 0.063 ± 0.016 & 6.667 & 0.003 ± 0.001 & 0.003 ± 0.001 & 0.004 ± 0.001 & 0.002 ± 0.001 & 0.000 \\
\cmidrule(lr){2-6} \cmidrule(lr){7-11}
Original + Strategies & 0.052 ± 0.016 & 0.046 ± 0.016 & 0.053 ± 0.015 & 0.058 ± 0.020 & 0.000 & 0.005 ± 0.002 & 0.003 ± 0.001 & 0.004 ± 0.001 & 0.005 ± 0.002 & 0.000 \\
BP-obs & 0.145 ± 0.063 & 0.406 ± 0.133 & \textbf{0.920 ± 0.037} & \textbf{0.971 ± 0.004} & 100.000 & 0.007 ± 0.003 & 0.009 ± 0.004 & 0.146 ± 0.059 & 0.671 ± 0.112 & 85.000 \\
BP-obs + Original & 0.139 ± 0.070 & 0.438 ± 0.086 & 0.913 ± 0.032 & 0.966 ± 0.003 & 100.000 & \textbf{0.009 ± 0.004} & 0.018 ± 0.006 & \textbf{0.379 ± 0.084} & 0.814 ± 0.095 & 100.000 \\
BP-obs + Original + Strategies & \textbf{0.178 ± 0.069} & \textbf{0.446 ± 0.095} & 0.911 ± 0.034 & 0.965 ± 0.003 & 100.000 & 0.007 ± 0.003 & \textbf{0.025 ± 0.007} & 0.369 ± 0.079 & \textbf{0.824 ± 0.098} & 100.000 \\  
\bottomrule
\end{tabular}
}
  \caption{The mean rewards of each baseline after a fixed number of steps (\emph{R@\{steps\}}) is used to measure the convergence rate of each algorithm. \emph{\% Solved} is the fraction of runs in which the agent reached a reward of over 0.9. We present the results for the \textit{Unlock} and \textit{Unlock-Pickup} environments. Results for all of the environments appear in the supplementary material.} 
  \label{tab:a2c_ppo_perf-unlock-combined}
\end{table*}

\def\figsize{0.3}
\begin{figure*}[htbp]
\centering
%  --  Row 1: 3 images  -- 
  \begin{subfigure}{\figsize\textwidth}
    \includegraphics[width=\linewidth]{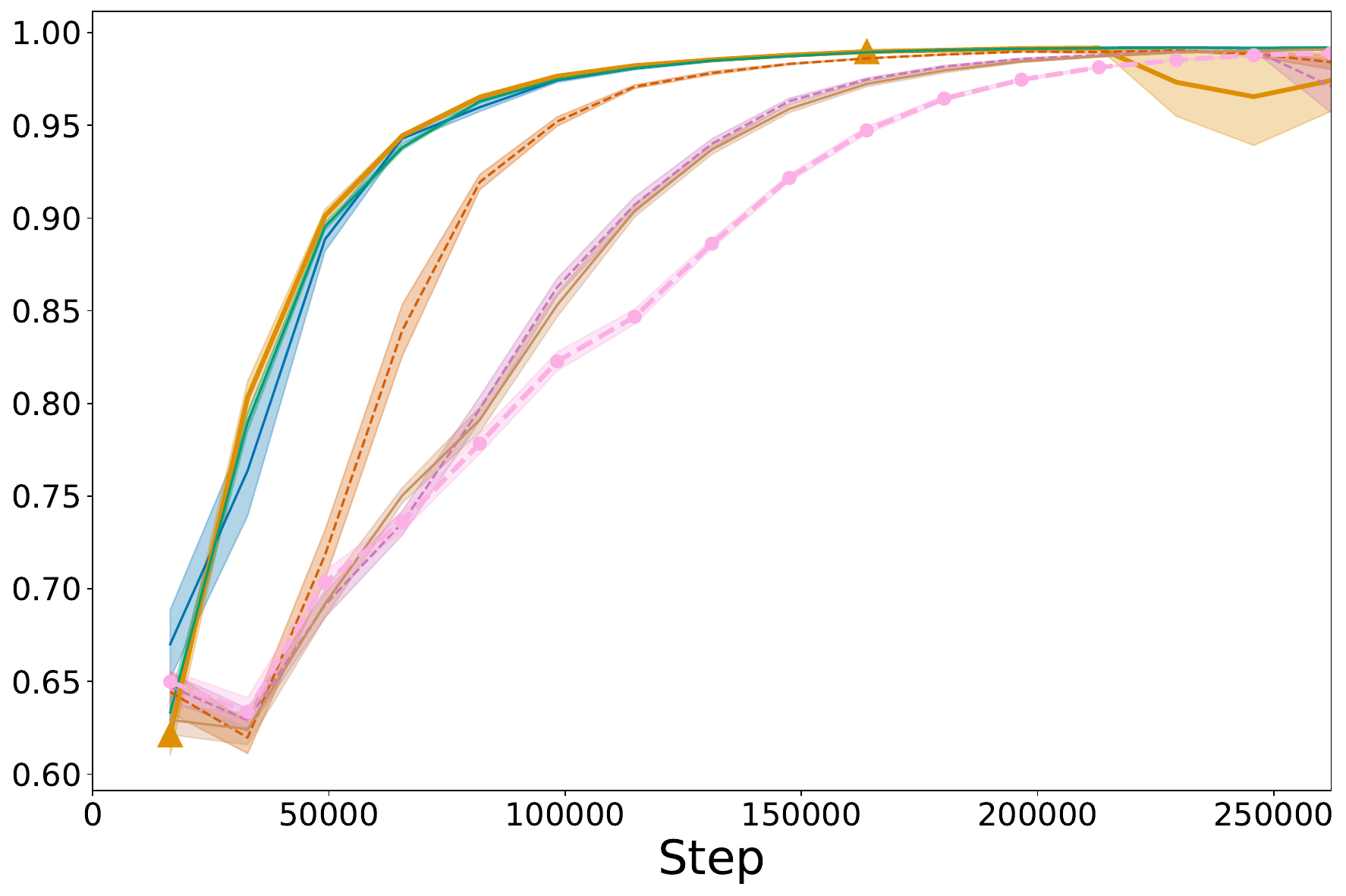}
    \caption{Empty 6x6}
  \end{subfigure}
  \hfill
  \begin{subfigure}{\figsize\textwidth}
    \includegraphics[width=\linewidth]{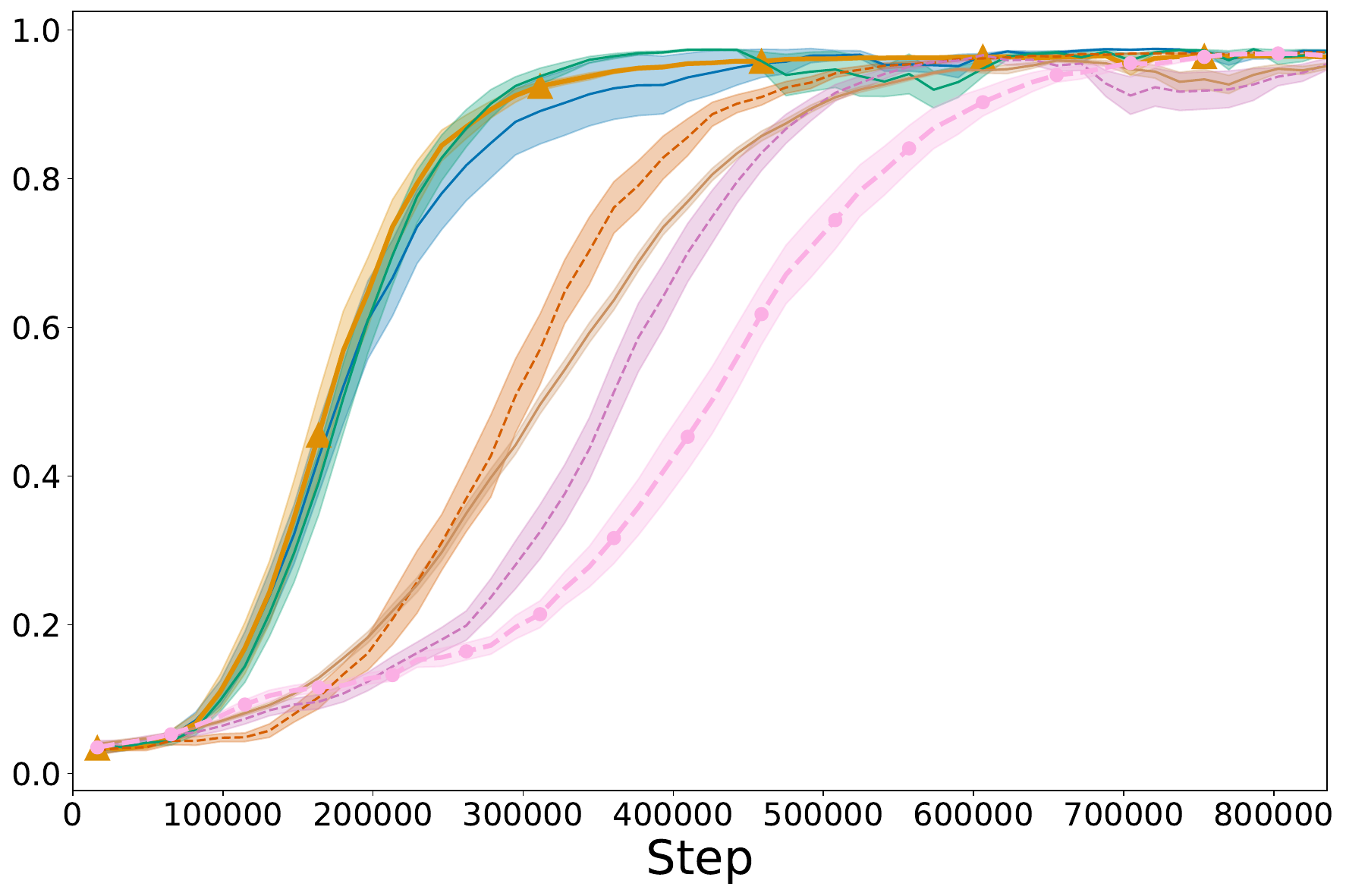}
    \caption{DoorKey 6x6}
  \end{subfigure}
  \hfill
  \begin{subfigure}{\figsize\textwidth}
    \includegraphics[width=\linewidth]{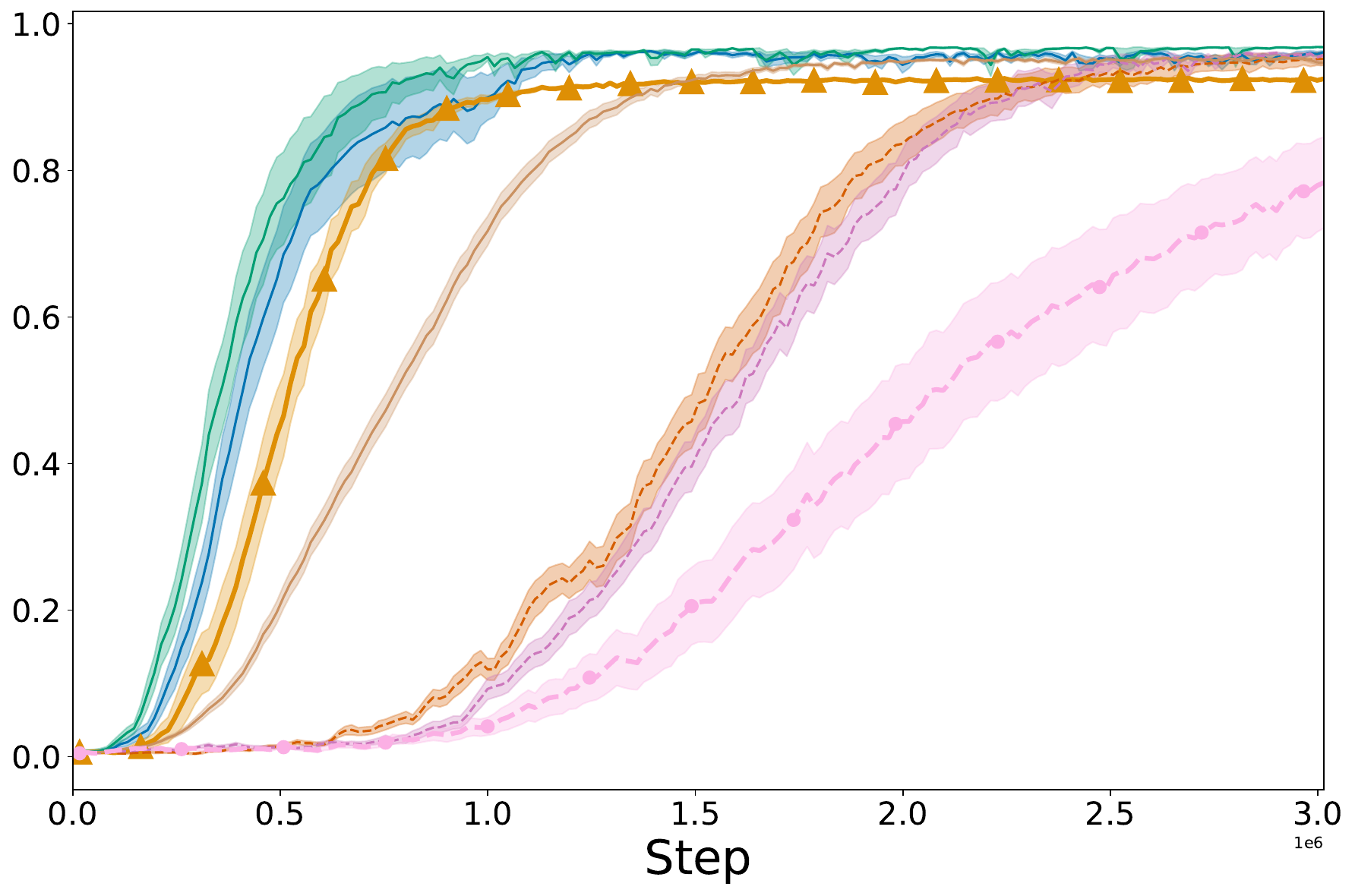}
    \caption{DoorKey 8x8}
  \end{subfigure}
  \medskip

%  --  Row 2: 3 images  -- 
  \begin{subfigure}{\figsize\textwidth}
    \includegraphics[width=\linewidth]{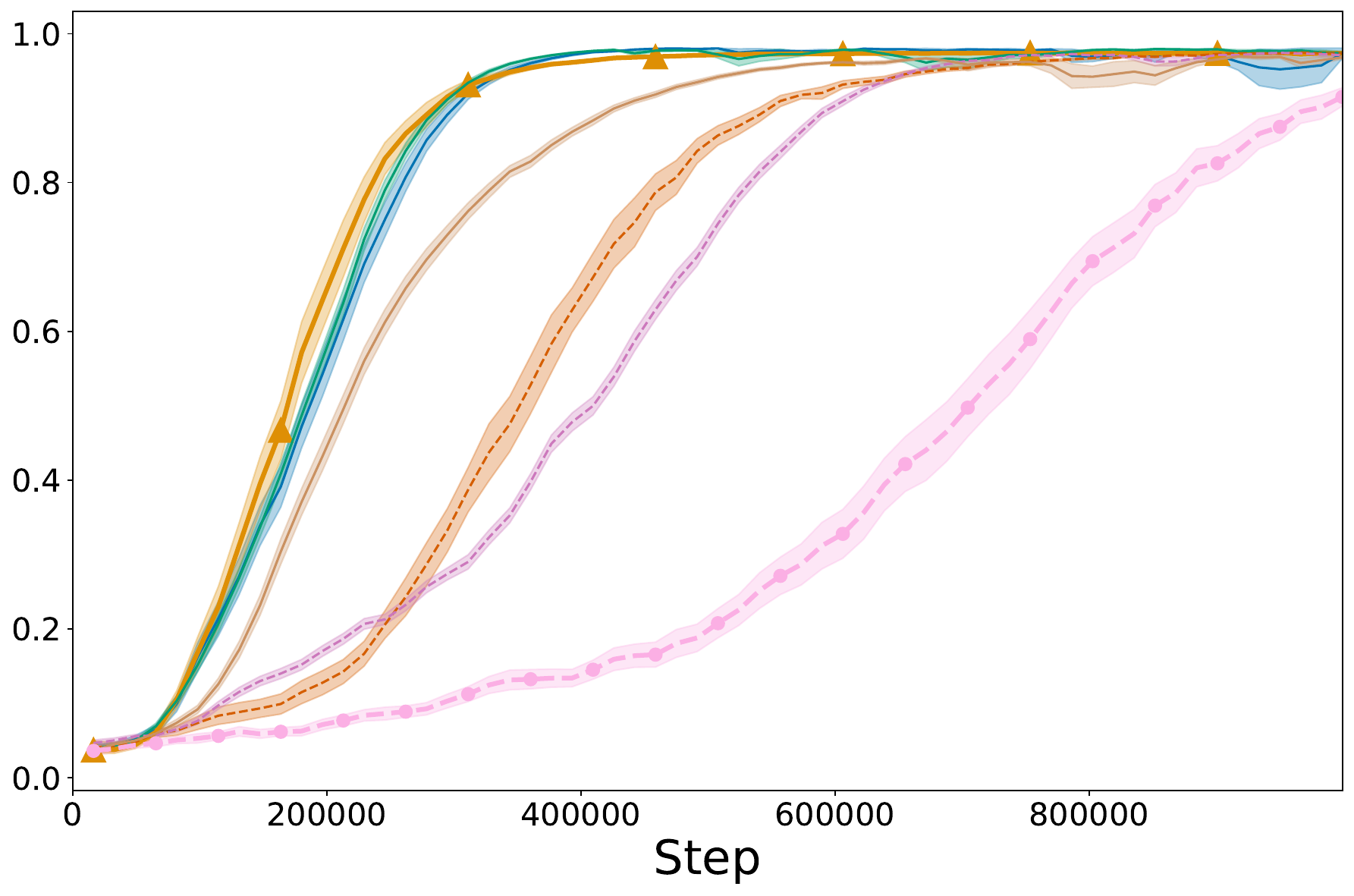}
    \caption{Unlock}
  \end{subfigure}
  \hfill
  \begin{subfigure}{\figsize\textwidth}
    \includegraphics[width=\linewidth]{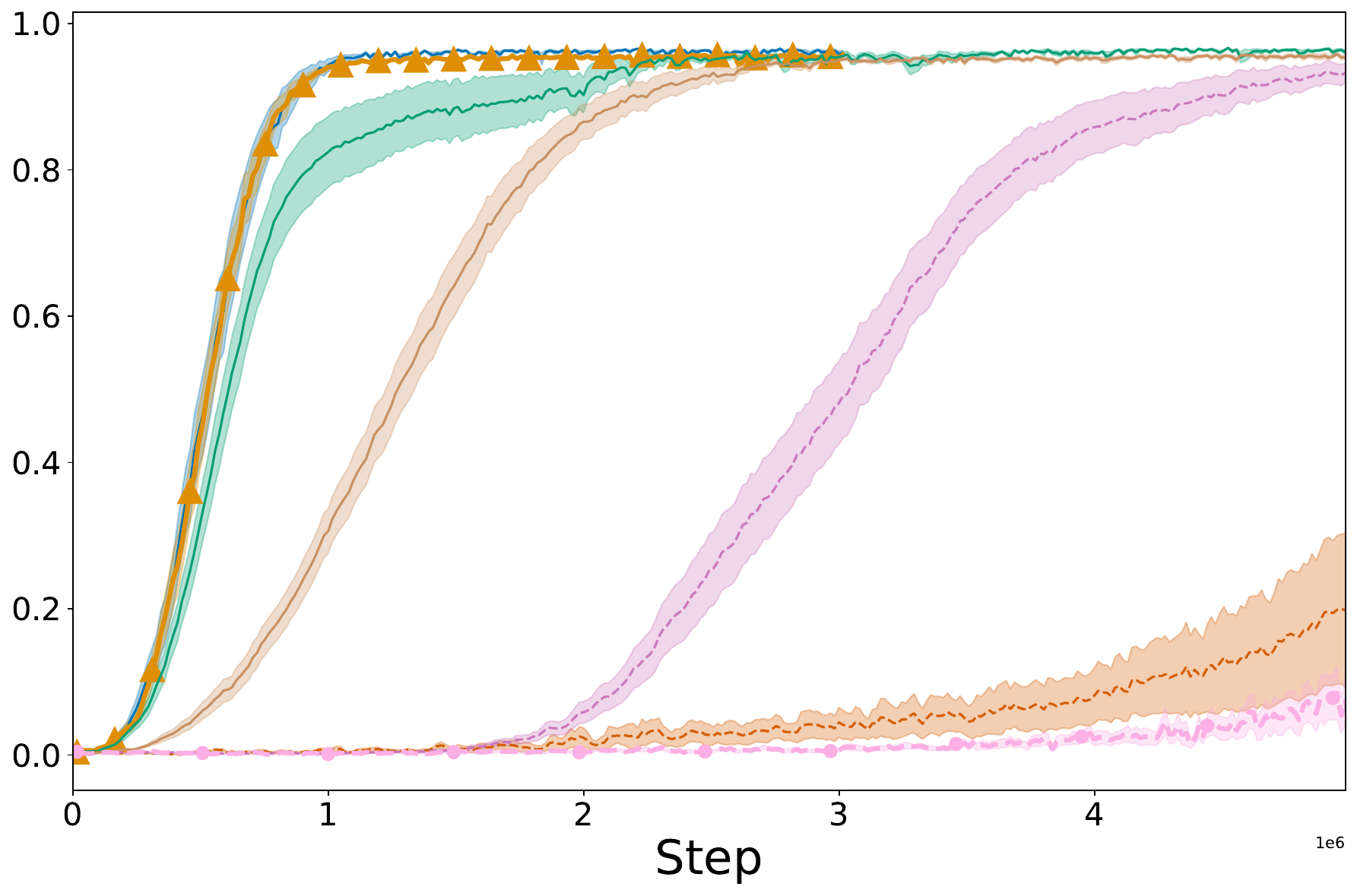}
    \caption{Unlock Pickup}
  \end{subfigure}
  \hfill
  \begin{subfigure}{\figsize\textwidth}
    \includegraphics[width=\linewidth]{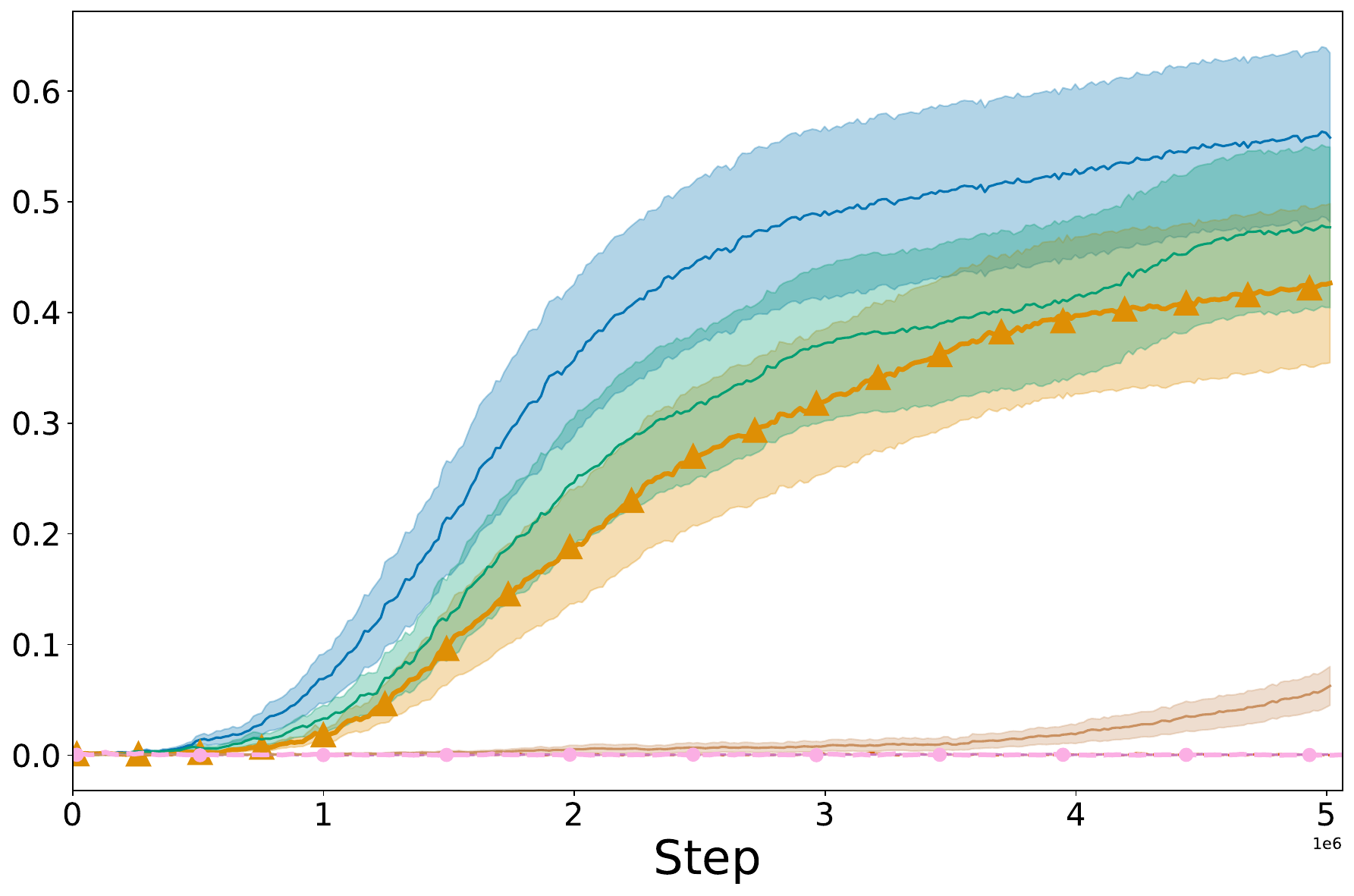}
    \caption{Blocked Unlock Pickup}
  \end{subfigure}
  \medskip

  %  --  Legend row  -- 
  \begin{subfigure}{\textwidth}
    \centering
    \includegraphics[width=\linewidth]{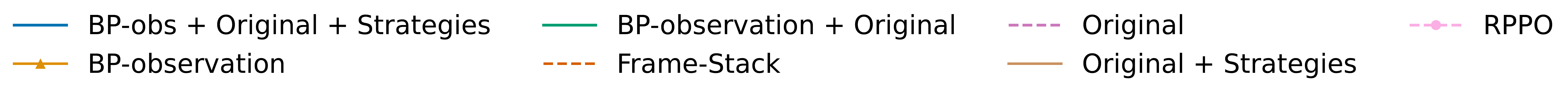}
    % \caption*{Legend for all plots}
  \end{subfigure}
\caption{Mean episode reward and standard error (shaded) of PPO agents throughout training across all six MiniGrid environments, comparing different observation configurations and Recurrent PPO. \cref{fig:a2c_results} reports the corresponding A2C results under the same observation configurations.}
\label{fig:ppo_results}
\end{figure*}

\begin{figure*}[htbp]
\centering
%  --  Row 1: 3 images  --
  \begin{subfigure}{\figsize\textwidth}
    \includegraphics[width=\linewidth]{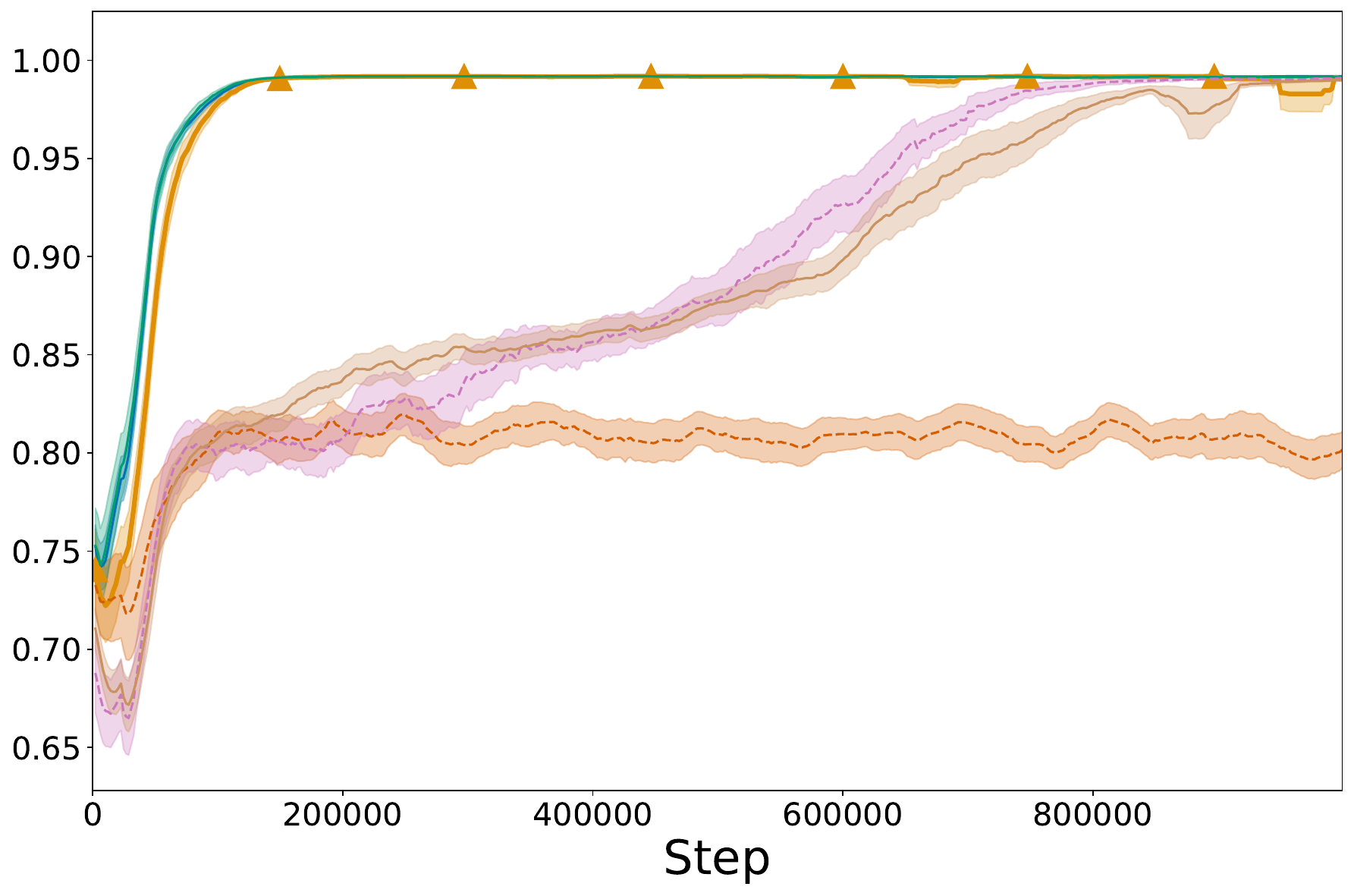}
    \caption{Empty 6x6}
  \end{subfigure}
  \hfill
  \begin{subfigure}{\figsize\textwidth}
    \includegraphics[width=\linewidth]{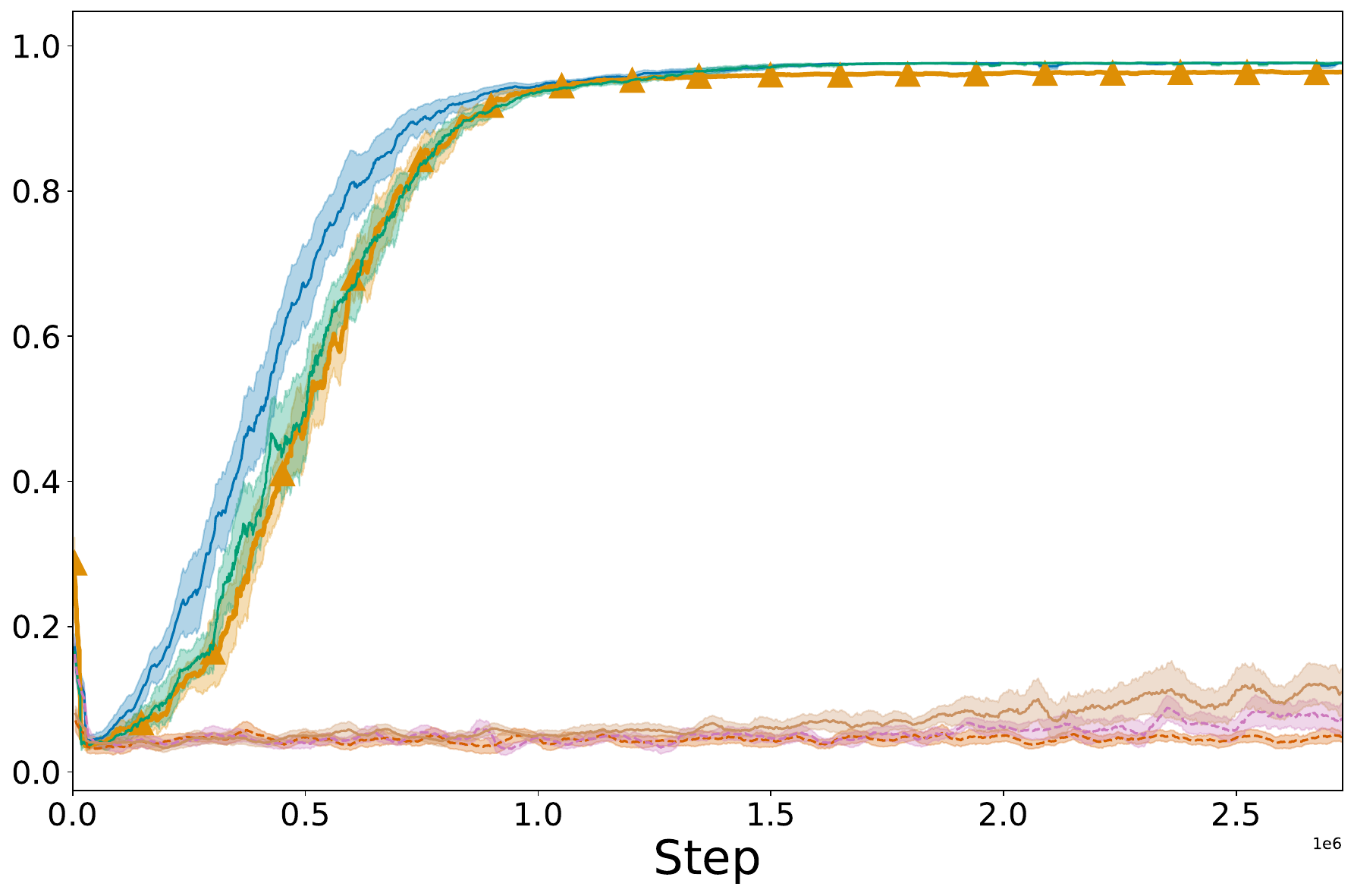}
    \caption{DoorKey 6x6}
  \end{subfigure}
  \hfill
  \begin{subfigure}{\figsize\textwidth}
    \includegraphics[width=\linewidth]{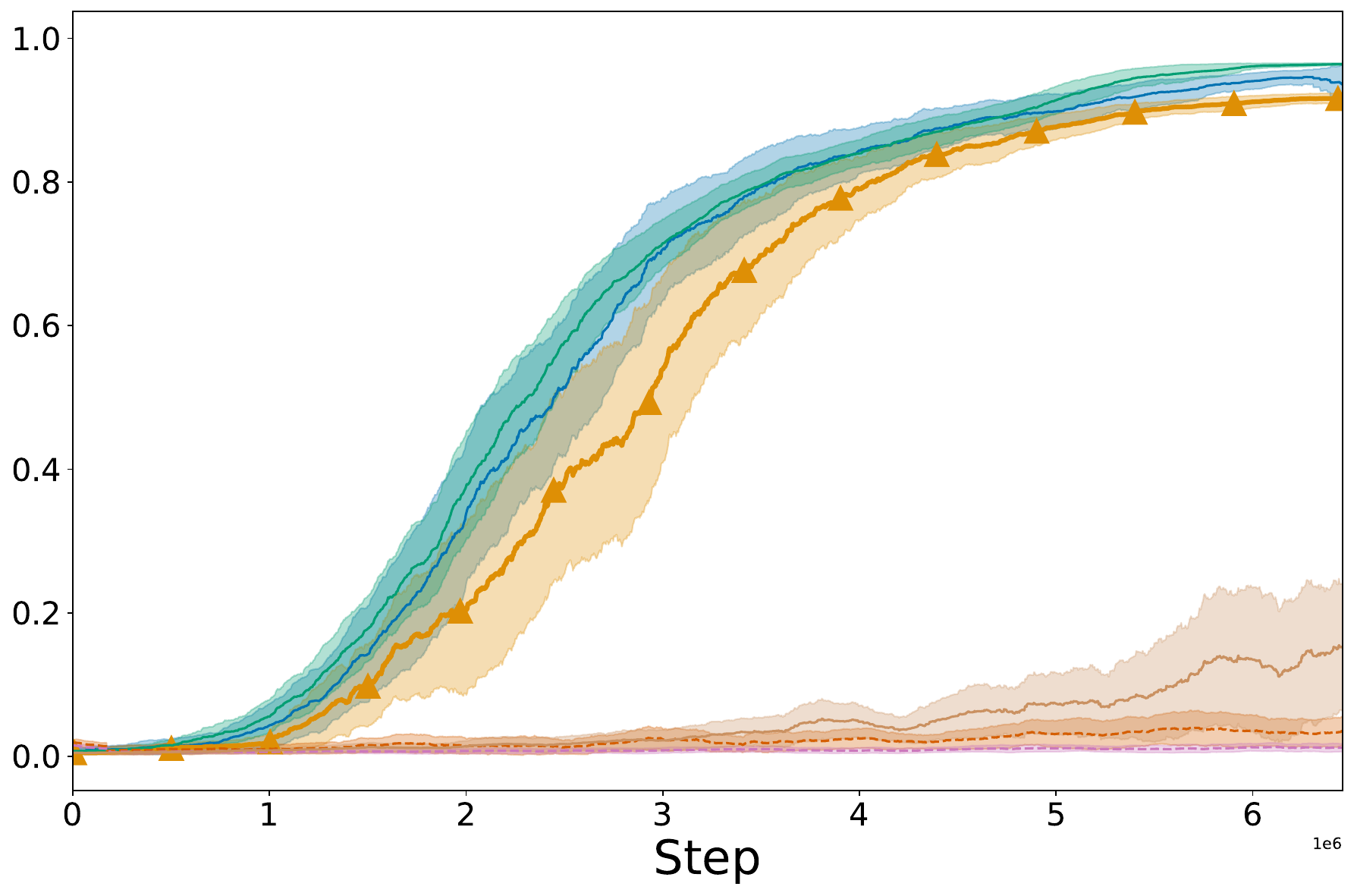}
    \caption{DoorKey 8x8}
  \end{subfigure}
  \medskip

%  --  Row 2: 2 images (centered)  --
  \hfill
  \begin{subfigure}{\figsize\textwidth}
    \includegraphics[width=\linewidth]{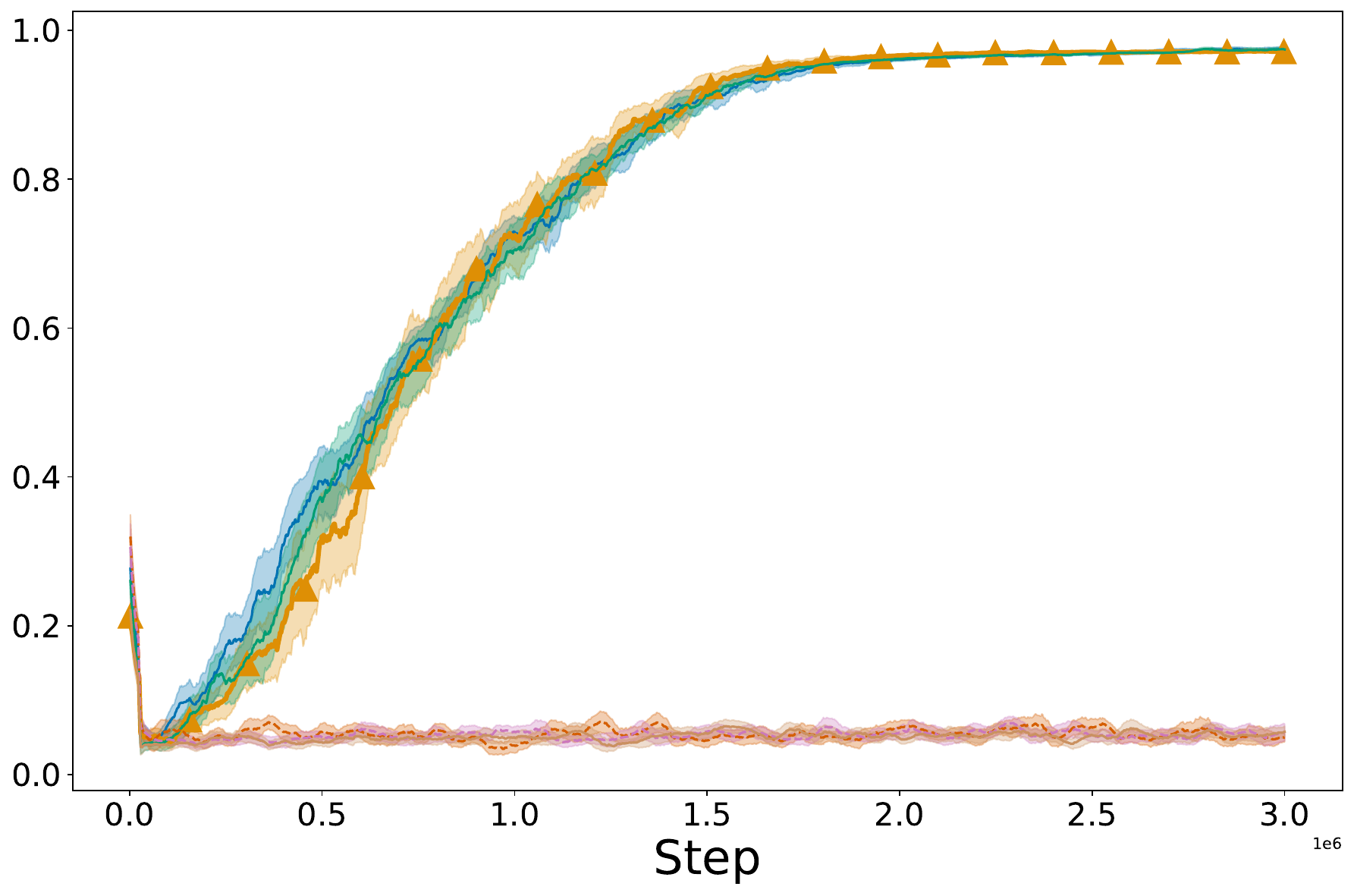}
    \caption{Unlock}
  \end{subfigure}
  \hfill
  \begin{subfigure}{\figsize\textwidth}
    \includegraphics[width=\linewidth]{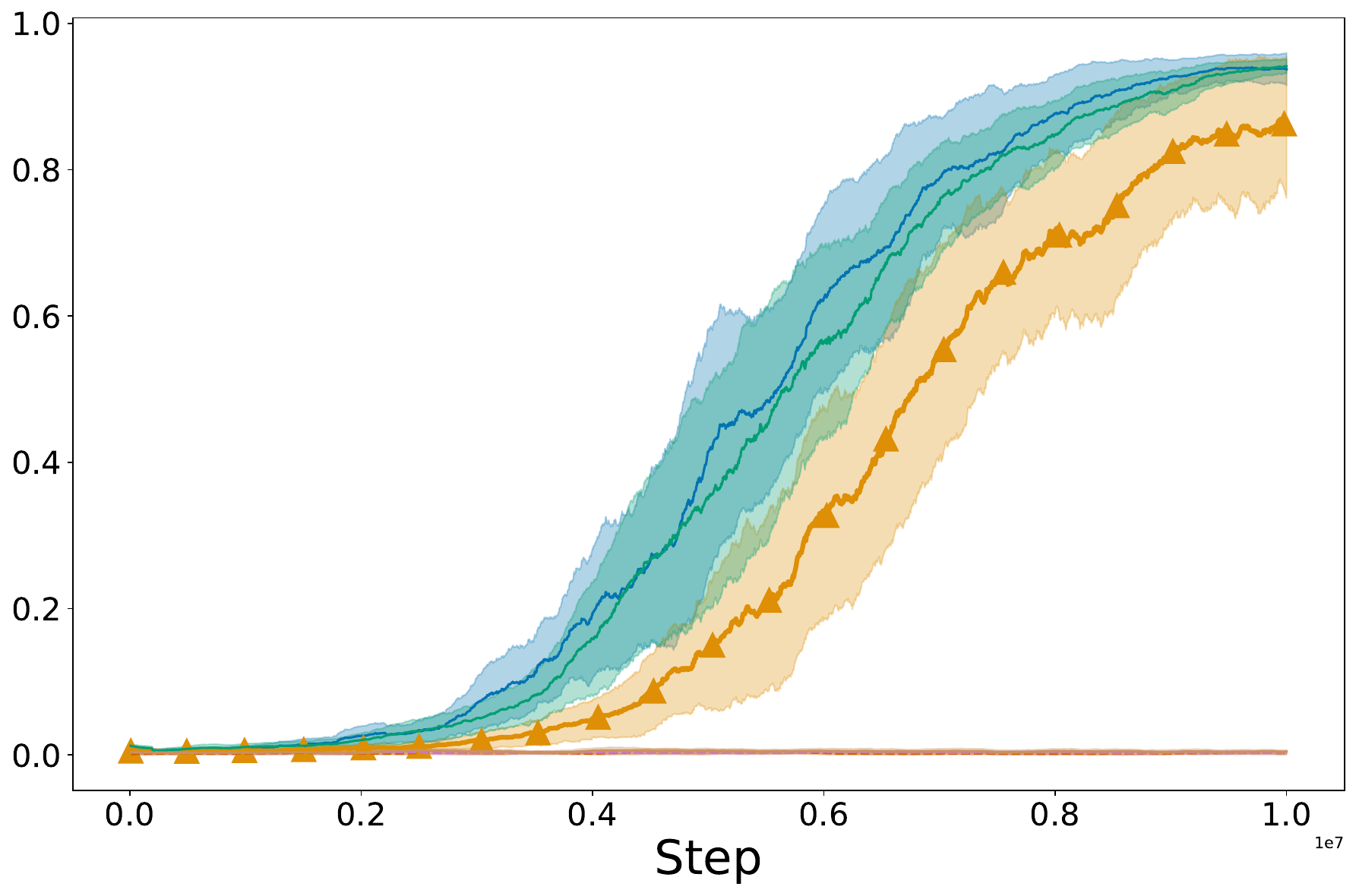}
    \caption{Unlock Pickup}
  \end{subfigure}
  \hfill
  \medskip

  %  --  Legend row  --
  \begin{subfigure}{\textwidth}
    \centering
    \includegraphics[width=\linewidth]{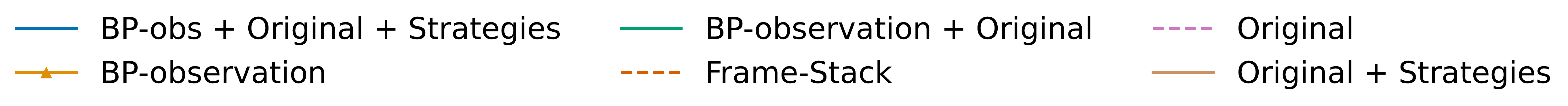}
  \end{subfigure}
\caption{Mean episode reward and standard error (shaded) of A2C agents throughout training across five MiniGrid environments, under the same observation configurations as \cref{fig:ppo_results}. \texttt{Blocked-Unlock-Pickup} is omitted because no configuration solved it under A2C. Each curve averages approximately 30 runs.}
\label{fig:a2c_results}
\end{figure*}

\section{Threats to Validity}
\label{sec:threats}
Our effectiveness measures---final episode reward, convergence rate, and sample efficiency---capture learning outcomes rather than direct software-engineering outcomes. The modularity and reuse claims are evidenced structurally from the implementation artifacts, not through a controlled human-effort study. To avoid attributing gains to information asymmetry, the grid baseline receives the same fully observable global state as the BP agent, and results are averaged over 30+ seeds with unpaired two-sample significance tests; hyperparameters were tuned on the grid observation and reused unchanged for the BP variants, if anything biasing against our method. A further construct-validity caveat concerns the \textit{Original + Strategies} baseline: our assumption that the hand-crafted BP-strategies represent a level of human effort comparable to writing the environment specification is an author judgment rather than a measured quantity, so a differently chosen strategy set could shift the manual-versus-automated comparison. We also do not provide a direct empirical comparison against declarative-modeling RL frameworks in this study; that comparison is conceptual and discussed in Related Work.

Our study is confined to six discrete, fully observable MiniGrid environments and two on-policy algorithms (PPO, A2C), so generalization to continuous, partially observable, or higher-dimensional domains is not established. Finally, the observation's $\Theta(\text{rows}\times\text{cols})$ growth (\cref{subsec:BPRL-Framework}) is a property of our current MiniGrid modeling---behaviors are instantiated per cell and per object---rather than of Behavioral Programming itself. We therefore claim behavioral structure and a single source of truth, and neither claim nor rely on compression or lifted generalization.

\section{Related Work}

%AEAE this section says nothing, i removed it.
% \subsection{Model-Driven Engineering and Software Engineering for ML}
% Model-driven engineering (MDE) advocates building software by constructing abstract models and systematically deriving concrete artifacts from them, so that a single model---rather than several hand-written, separately maintained artifacts---is the authoritative source of a system's behavior~\cite{schmidt2006mde, france2007mde}. \MethodName{} applies this principle to reinforcement-learning systems: the same behavioral specification that defines the environment is the model from which the observation encoder is derived, reducing duplicated knowledge and potential divergence between environment dynamics and observation construction. We position \MethodName{} as a software-engineering motivated approach to representation design rather than as a new learning algorithm; in this paper, the empirical evaluation focuses on learning outcomes, while software-engineering benefits are argued structurally and left for future user studies.

\subsection{Declarative Environment-Modeling Languages}
\label{related-work:declarative-languages}
A long line of work in automated planning specifies environment dynamics declaratively. PDDL~\cite{mcdermott1998pddl}, descended from STRIPS, describes a state as a set of true predicates and actions as lifted precondition--effect schemas; RDDL~\cite{sanner2010rddl} extends this to factored, stochastic MDPs and POMDPs whose semantics are a lifted dynamic Bayesian network. Recent frameworks make the link to RL explicit: PDDLGym~\cite{silver2020pddlgym} and pyRDDLGym~\cite{taitler2022pyrddlgym} construct learning environments whose observations \emph{are} the relational or factored state of the very model that defines the dynamics. In this sense, the single-source-of-truth idea at the heart of \MethodName{}---one model serving as both environment and observation---has a precedent in the declarative-planning setting.

% Our discussion here is conceptual positioning rather than an empirical benchmark: this paper does not include a direct experimental comparison against these declarative frameworks.

\MethodName{} differs in the \emph{nature} of the model and of the structure it exposes. PDDL and RDDL states are declarative snapshots: assignments of truth values to predicates or fluents. A BP model is procedural and scenario-based, and the observation we read off captures \emph{temporal and behavioral} structure (where each requirement is in its lifecycle) rather than a static fact set. Two further distinctions follow: BP composes \emph{non-intrusively}, so new mechanics are added as independent b-threads, and the observation expands automatically; and \MethodName{} plugs into standard deep-RL pipelines rather than symbolic planners. Conversely, declarative languages retain strengths we do not claim---mature solver ecosystems and benchmarks, native stochastic and continuous dynamics (RDDL), and relational representations that learners can exploit to generalize across instance sizes---a direction we note as future work.

\subsection{Representation Learning for State and Action Spaces}

Efficient representation of states is a fundamental component for improving generalization, exploration, and learning efficiency in Deep Reinforcement Learning (DRL). Consequently, prior work has largely focused on the challenge of learning compact, meaningful features from high-dimensional data. For instance, in the context of exploration, \cite{liu2022count} introduce an embedding network designed to aggregate similar states; by utilizing binary codes to track state visitation, their method explicitly encourages the agent to explore novel areas. Other approaches emphasize the importance of capturing temporal dynamics: \cite{doerr2018probabilistic} propose the use of variational methods to train probabilistic models for time-series data, while \cite{luis2024uncertainty} incorporate specialized Kalman filter layers to enable uncertainty-aware inference, particularly in partially observable domains.

Beyond pure state representations, recent research has also explored joint state-action embeddings. \cite{pritz2021jointly} propose a unified embedding approach that effectively bridges the gap between model-based and model-free methods. Focusing on interaction granularity, \cite{fujimoto2023sale} introduce SALE, which models fine-grained state-action interactions to improve performance in continuous control tasks using TD3, whereas \cite{yan2024enhancing} present STAR to specifically capture complex relationships in visually rich tasks. Finally, \cite{zambaldi2019deep} incorporate relational inductive biases directly into the representation learning process, generating state-action embeddings that explicitly capture the underlying relational structures present in the environment.

\subsection{BP-Based Approaches}
\label{realted-work:bp-based-approaches}
% Neuro-symbolic RL integrates symbolic reasoning with neural methods to enhance interpretability, generalization, and sample efficiency~\cite{NeuroSymnolicRLSurvey}. Common approaches embed symbolic rules, logic constraints, or planning modules into the policy optimization process--often for reward shaping or action guidance--using reasoning engines or differentiable inference. 

% \subsection{Integration of BP and Reinforcement Learning}

The integration of BP with RL has been gaining attention as a way to inject modularity, domain knowledge, and constraints into the learning process. The central motivation is to leverage BP's scenario-based modeling to define behavioral specifications that guide or augment learning. For instance, BP has been used to create high-level behavior modules in robotics, ensuring DRL agents learn policies aligned with complex behavioral patterns~\cite{ElyasafRoboCup}.
BP has also been employed to inject expert knowledge into an agent's reward structure, improving adaptability to new requirements without retraining~\cite{yerushalmi2022scenarioassisteddeepreinforcementlearning}. 
Scenario-based programming was introduced for constrained RL in robotics, enabling expert-defined safety and efficiency constraints and yielding agents that were both high-performing and compliant~\cite{corsi2022constrained}.
Beyond constraints specification, BP has also been proposed as a unifying abstraction to integrate formal methods with DRL, guiding policy learning to avoid undesired behaviors~\cite{bppy}.

Unlike prior approaches that use BP to shape rewards or constrain behavior, we use BP to model the environment, leveraging its procedural structure to automatically extract symbolic, task-relevant state representations. This shifts BP's role from policy supervision to observation construction, enabling agents to learn from states that reflect the environment's modular and procedural logic.

\subsection{Foundational Algorithms and Structured Representations}
Several foundational algorithms have shaped the landscape of representation learning in DRL. \cite{lillicrap2015continuous} introduce DDPG, which adapts Q-learning to continuous action spaces using a model-free, off-policy actor-critic approach. SAC \cite{haarnoja2018soft} achieves sample-efficient and robust performance by learning stochastic policies in continuous action spaces. Other approaches focus on the state representation itself, such as learning structured world models that explicitly capture objects and their interactions \cite{kipf2019contrastive}. Separately, HER~\cite{andrychowicz2017hindsight} provides a novel way to learn from failures by relabeling them as successful attempts toward different goals, thus structuring the learning process more effectively. 

\subsection{Symbolic Task Specifications and State Abstractions in RL}

Neuro-symbolic RL integrates symbolic reasoning into neural learning to enhance efficiency and interpretability~\cite{NeuroSymnolicRLSurvey}. Common approaches utilize temporal logic or automata to guide learning, often through reward shaping or exploration. For instance, Reward Machines~\cite{Icarte2018} and related methods~\cite{Camacho2019, Hasanbeig2021} use finite-state machines to decompose non-Markovian tasks or segment behaviors. However, these methods typically focus on guiding the reward signal or policy, rather than constructing the agent's observation space.

Other works target state abstraction directly. \cite{Bai2016} derive abstractions via hierarchical planning, while others induce sub-MDPs through abductive reasoning~\cite{Wang2025} or embed task automata to represent symbolic goals~\cite{yalcinkaya2024compositional}. These methods generally rely on explicit logical specifications, learned predicates, or inference engines.

In contrast, BPRL leverages the environment's implementation itself -- specifically the Behavioral Programming (BP) model -- to generate the state representation. Instead of synthesizing automata or defining auxiliary predicates, BPRL directly exposes the internal synchronization state of environment b-threads. This yields a structured, modular, and semantically typed observation derived inherently from the environment's operational logic, eliminating the need for separate formal task specifications or predicate learning.

\section{Conclusions and Future Work}
We presented \MethodName{}, a model-driven approach to building reinforcement-learning systems in which a single behavioral specification serves as both the environment and the agent's observation encoder. By writing the environment as a set of b-threads and reading their synchronization state off automatically, \MethodName{} collapses two artifacts that are conventionally written and maintained separately into one source of truth, removing a class of consistency defects and eliminating the manual feature-engineering step. The specification is assembled from a small, reusable set of behaviors composed non-intrusively, so new environments are built by composition rather than rewriting and the observation scales with the model automatically. Our study of six MiniGrid environments and two RL algorithms shows that this unified, auto-derived representation is not only an engineering convenience but is \emph{effective}: it matches or improves on the conventional hand-built grid input, and on the harder long-horizon tasks it substantially improves sample efficiency. The benefit is structural---the derived observation exposes each behavior's latent, temporally evolving state as separable, semantically typed dimensions.

Several directions follow naturally from the software-engineering framing. Because the specification is a BP model with formal, executable semantics, it is amenable to verification and model checking: future work can analyze and prove properties of the very same artifact that runs the environment and drives the observation. We also plan to grow the component library to richer domains, including continuous and robotic settings where BP has been applied using SMT solvers for real-valued constraints (\cref{realted-work:bp-based-approaches}). In parallel, we plan to study partial observability by using BP to model belief states or agent memory rather than global environment state. Relatedly, since the current observation flattens the b-program's structure (\cref{sec:threats}), exposing its lifted, relational form to a relational policy is a promising route to representations that generalize across environment sizes---mirroring how relational learners exploit declarative planning models (\cref{related-work:declarative-languages}). Finally, a controlled user/effort study would quantify the maintenance and reuse benefits the paper argues for structurally.

\section{Data and Artifact Availability}
To support reproducibility and independent verification, our complete implementation---the BP component library, all six MiniGrid environment specifications, the automatic observation-derivation wrapper, the PPO/A2C training pipeline, and the experiment configurations---is released as an open artifact. The repository is available at \url{https://github.com/ronTohar1/Minigrid_BP_implementation}.

% \appendix
% \include{Supplementary_materials}

\bibliographystyle{IEEEtran}
\bibliography{Bibliography}

%%%%%%%%%%%%%%%%%%%%%%%%%%%%%%%%%%%%%%%%%%%%%%%%%%%%%%%%%%%%%%%%%%%%%%%%%%%%%%%
% APPENDIX
%%%%%%%%%%%%%%%%%%%%%%%%%%%%%%%%%%%%%%%%%%%%%%%%%%%%%%%%%%%%%%%%%%%%%%%%%%%%%%%
\newpage
% Supplementary material is submitted separately (ICSE: appendices count toward the 10-page limit).
% To build the combined version for internal review, uncomment the three lines below.
% \appendix
% \onecolumn
% \include{Supplementary_materials}

\end{document}